\documentclass[11pt]{article}

\usepackage[preprint]{acl}
\usepackage{times}
\usepackage{latexsym}
\usepackage[T1]{fontenc}
\usepackage[utf8]{inputenc}
\usepackage{microtype}
\usepackage{inconsolata}

\usepackage{graphicx}
\usepackage{amsmath,amssymb,amsthm}
\usepackage{booktabs,tabularx,array}
\usepackage{algorithm,algpseudocode}

\newtheorem{proposition}{Proposition}[section]
\newtheorem{theorem}[proposition]{Theorem}
\newtheorem{lemma}[proposition]{Lemma}

\theoremstyle{definition}

\theoremstyle{remark}

\newcommand{\E}{\mathbb E}

\newcommand{\ind}{\mathbf 1}
\newcommand{\R}{\mathbb R}
\newcommand{\relu}[1]{\left[#1\right]_+}
\newcommand{\hist}{\mathcal H}
\newcommand{\eligible}{\mathcal E}
\newcommand{\method}{\textsc{Parex}}
\DeclareMathOperator*{\argmin}{arg\,min}

\title{PAREX: Gold-Free Answer-Preserving Early Exit for Reasoning Models}

\author{
  Ke Xiao\thanks{\ \ Corresponding author.},
  Qiyuan Wang,
  Christos Anagnostopoulos,
  Dongzhu Liu\\
  School of Computing Science, University of Glasgow, Glasgow, United Kingdom \\
  \texttt{\{Ke.Xiao, Qiyuan.Wang, Christos.Anagnostopoulos, Dongzhu.Liu\}@Glasgow.ac.uk}
}

\begin{document}
\maketitle
\begin{abstract}
Large reasoning models often reach their eventual answer well before finishing long chain-of-thought traces, incurring substantial redundant computation during serving. Existing training-free early-exit heuristics rely on fixed thresholds on intermediate-answer confidence or cross-step answer consistency whose reliability drifts across models and tasks, while learning from service logs faces a partial-feedback asymmetry because early exits leave uninterrupted endpoints unobserved. We propose \method{}, a gold-free early-exit framework governed by a single predicted-disagreement target with frozen base-model weights. \method{} trains a compact trajectory predictor online from exact endpoint comparisons on completed traces and reusable proxy labels obtained by comparing earlier trial answers against the delivered early-exit answer, paired with a log-threshold controller offering distribution-free score regulation and fixed-threshold optimality. Across diverse reasoning models and benchmarks, \method{} substantially lowers serving computation while maintaining strong accuracy, low endpoint disagreement, and markedly tighter cross-workload stability than fixed-cutoff baselines. Controlled ablations confirm the distinct roles of online control, proxy feedback, and trajectory cues.
\end{abstract}
% ===== Section 1: introduction =====
\section{Introduction}
\label{sec:intro}

Large reasoning models solve complex problems by generating extended chain-of-thought traces before producing an answer~\citep{wei2022cot,guo2025deepseekr1,yang2025deer}. In sequential serving and resource-constrained deployments, however, uninterrupted generation incurs substantial latency and compute cost, much of which goes towards verifying or revisiting an answer already reached earlier in the trace. Inference-time early exit offers a practical way to reduce this cost without modifying model weights: methods such as DEER~\citep{yang2025deer} elicit trial answers during reasoning and stop based on confidence.

For live services, the key challenge is learning when an intermediate answer will match the endpoint of uninterrupted reasoning. Static token caps cannot adapt to cross-request variation in settling times. Training-free methods apply preset rules to trial-answer confidence~\citep{yang2025deer}, confidence dynamics~\citep{hosseini2026codestop}, or answer consistency~\citep{fu2025dynasor,mao2026escot}. 
However, a fixed raw cutoff does not directly specify an endpoint-disagreement level, and its induced tradeoff varies across models, tasks, and probing protocols. Load-aware LASER~\citep{tang2026laser} adapts thresholds and budgets to serving load and difficulty, while LearnStop~\citep{dong2026learnstop} studies cost-aware stopping via gold-labelled offline training and risk calibration. Preserving the uninterrupted endpoint answer avoids gold labels via answer comparisons~\citep{schuster2022calm,mao2026escot}, but faces an apple-tasting feedback asymmetry~\citep{helmbold2000apple,raman2024apple}: early exit saves compute yet hides the exact endpoint labels needed to learn when to stop, while extra full completions to gather exact labels can offset those compute savings.

We propose \method{} (\textbf{P}roxy-supervised \textbf{A}nswer-preserving \textbf{R}egulated \textbf{Ex}it), a gold-free framework for adapting the compute--preservation tradeoff around a user-specified predicted-disagreement target $s^*$. Completed requests provide endpoint comparisons; early exits provide proxy comparisons against the delivered answer. A compact predictor learns from this feedback, and a controller adjusts the exit threshold to regulate average predicted disagreement. Our analysis connects this adaptation to cost minimisation within a fixed-threshold family and gives a finite stream bound on delivered scores.

\begin{figure*}[t]
 \centering
 \includegraphics[width=0.96\textwidth]{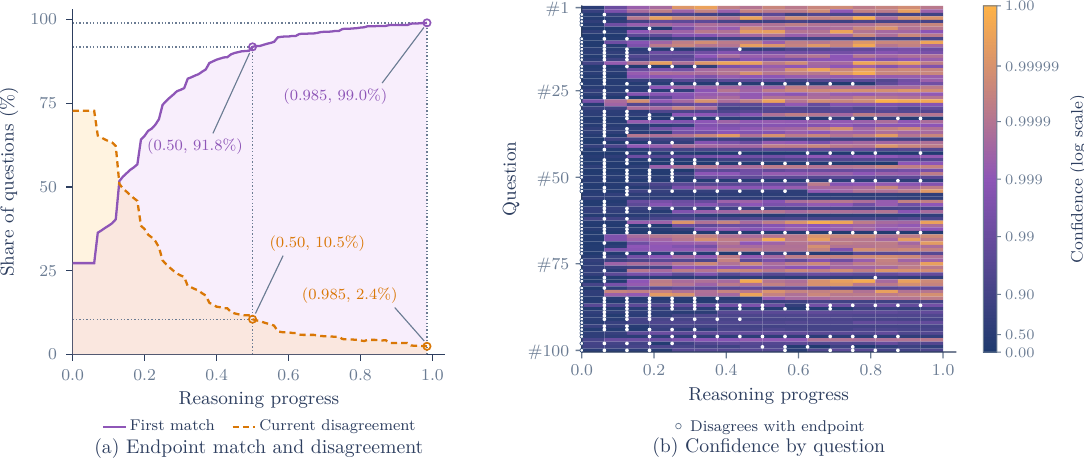}
 \caption{\textbf{Early availability, disagreement decay, and confidence dynamics} (Qwen3.5-9B on 1,200 MATH dev questions; 8,192-token budget, probed every 512 tokens from token~0). (a)~Cumulative first endpoint match and current endpoint disagreement vs.\ normalised progress. (b)~Trial-answer confidence and endpoint disagreement (white markers) on 100 budget-reaching runs across 16 nonterminal checkpoints ($0$--$7680$).}
 \label{fig:motivation}
\end{figure*}

Our main contributions are:
\begin{itemize}
  \item \textbf{Gold-free formulation.} We cast early exit as preserving uninterrupted endpoint answers, exposing the tension between early-exit savings and exact-label acquisition, where extra full completions can offset compute gains.
  \item \textbf{Method and guarantees.} We introduce \method{}, combining exact and proxy labels with online log-threshold control towards target $s^*$, backed by fixed-threshold optimality and finite-stream score bounds.
  \item \textbf{Empirical validation.} Across two models and three benchmarks, \method{} roughly halves compute with the tightest cross-workload spread, while ablations isolate control, proxy feedback, and trajectory cues.
\end{itemize}

% ===== Section 2: motivation and observations =====
\section{Motivation and Observations}
\label{sec:motivation}
\label{sec:obs_opportunity}
\label{sec:obs_confidence}

When does an intermediate answer first match a reasoning model's final answer? Can observable signals recognise this agreement? We inspect Qwen3.5-9B on 1,200 MATH development questions (8,192-token reasoning budget), eliciting branched trial answers at token~0 and every 512 tokens without altering the main trace, comparing them retrospectively to the endpoint.

\paragraph{Early endpoint availability.}
Fig.~\ref{fig:motivation}(a) plots cumulative first endpoint match alongside current endpoint disagreement across normalised progress. Although an endpoint-matching answer appears within the first half of reasoning on 91.8\% of questions (99.0\% before completion), 10.0\% of matching runs later revert to a disagreeing answer, so current disagreement declines gradually from 72.8\% at token~0 to 10.5\% at the midpoint and 2.4\% near completion. This gradual stabilisation and wide variation in settling times motivate adaptive stopping informed by progress.

\paragraph{Confidence concentration and disagreement.}
Fig.~\ref{fig:motivation}(b) shows trial-answer confidence---the geometric mean of generated answer-token probabilities (Section~\ref{sec:features})---with white markers denoting endpoint disagreement. Across all 1,200 runs, nearly two-thirds of nonterminal readouts already exceed 0.95 confidence, yet 4.4\% in $[0.95, 0.99)$ (0.87\% overall above 0.95) still disagree. Even above 0.95 confidence, disagreement drops over sixfold from the first to final quarter of reasoning (2.63\% to 0.40\%) and from zero to at least two consecutive matching checkpoints (3.70\% to 0.57\%), showing that progress and persistence complement confidence. Moreover, Table~\ref{tab:main_results} and Fig.~\ref{fig:main_overview}(a) show fixed confidence thresholding ($\lambda=0.95$) spans 0.63\%--6.80\% disagreement across workloads, motivating adaptive control over all three cues.

% ===== Section 3: problem setting =====
\section{Problem Setting}
\label{sec:problem}
\label{sec:setting}
\label{sec:quality}
\label{sec:cost}

Our objective is to learn an early-exit rule that reduces serving computation while offering an adjustable tradeoff with terminal disagreement using only information revealed during service.

\paragraph{Reasoning traces and trial answers.}
Requests arrive sequentially as a stream, each with input $x_i$ and reasoning budget $B_i$; its uninterrupted trace ends at natural termination or budget exhaustion. A checkpoint protocol (e.g., a periodic token grid) indexes checkpoints $k=0,\ldots,K_i$, where $n_{i,0}=0$ precedes reasoning, $n_{i,k}$ counts generated reasoning tokens, and $K_i$ is the endpoint. At each checkpoint, a branched greedy readout leaves the trace unchanged and yields a trial answer $a_{i,k}$ and its confidence $C_{i,k}\in[0,1]$ (Section~\ref{sec:features}) whenever extraction succeeds. The same readout at $K_i$ defines the paired reference $a_i^{\mathrm{ref}}=a_{i,K_i}$.

\paragraph{Terminal disagreement and observable feedback.}
Let $a\equiv a'$ denote answer equivalence under a fixed checker. A stopping policy selects $T_i\le K_i$, returning an extracted trial answer $a_{i,T_i}$ on early exit ($T_i<K_i$) or $a_i^{\mathrm{ref}}$ at completion ($T_i=K_i$). Its terminal-disagreement loss is
\begin{equation}
 D_i(T_i) = \ind\{T_i < K_i\}\,\ind\{a_{i,T_i} \not\equiv a_i^{\mathrm{ref}}\}.
 \label{eq:disagreement}
\end{equation}
The disagreement rate averages $D_i(T_i)$ over all served requests; gold accuracy is evaluated separately and differs from full-run accuracy by at most the disagreement rate when equivalent answers share correctness (Appendix~\ref{app:accuracy}). Decisions at checkpoint~$k$ may use only the current-request history $\hist_{i,k}$ ($x_i, B_i$, prefix, and prior trial readouts/confidences) and prior service history $\hist_{i-1}$. Completing a request reveals $a_i^{\mathrm{ref}}$, whereas early exit leaves $a_i^{\mathrm{ref}}$ and $D_i(T_i)$ unobserved.

\paragraph{Computation cost.}
Within-request computation $\mathcal C_i(k)$ charges prefill, reasoning, readouts, and scoring through checkpoint~$k$, satisfying
\begin{equation}
 0 \le \mathcal C_i(0) \le \cdots \le \mathcal C_i(K_i).
 \label{eq:request_cost}
\end{equation}
Every intermediate readout and scoring step is charged to $\mathcal C_i(k)$, whereas \textbf{Full} performs only complete reasoning and one terminal readout without monitoring overhead. Across $M$ served requests, within-request cost is $\sum_{i=1}^{M}\mathcal C_i(T_i)$. Post-delivery overhead and component accounting appear in Appendix~\ref{app:cost_accounting}.

% ===== Section 4: methodology =====
\section{Methodology}
\label{sec:method}

Since terminal disagreement $D_i$ is unobserved after early exit, \method{} separates prediction from control with frozen weights. A compact predictor estimates checkpoint risk while an online controller regulates delivered scores towards $s^*$. Algorithm~\ref{alg:method} (Appendix~\ref{app:algorithm}) summarises the loop.

\subsection{Learning a disagreement predictor from service feedback}
\label{sec:predictor}
\label{sec:features}
\label{sec:labels}
\label{sec:lifecycle}

\paragraph{Features and logistic score.}
At each eligible nonterminal checkpoint~$k$, we combine three observable signals: confidence, progress, and persistence. Confidence $C_{i,k}$ is the geometric mean of selected answer-content token probabilities (normalising across answer length and excluding prompts and formatting delimiters). Since $C_{i,k}$ clusters near one, we use log-complement scale:
\begin{equation}
 z_{i,k}=-\log_{10}\!\bigl(\max\{1-C_{i,k},\epsilon\}\bigr),
 \label{eq:z}
\end{equation}
bounding $z_{i,k}\in[0,-\log_{10}\epsilon]$ ($0<\epsilon<1$). Because uninterrupted length is unknown online, reasoning progress is $u_{i,k}=n_{i,k}/B_i$ (the online counterpart to Fig.~\ref{fig:motivation}a). The persistence $r_{i,k}\in\{0,\ldots,k\}$ counts consecutive preceding checkpoints whose valid answers match $a_{i,k}$.

To capture nonlinear confidence dependence while keeping fitting convex, we place $\kappa_0=0$ and $L$ empirical quantile breakpoints $\kappa=(\kappa_1,\ldots,\kappa_L)$ on observed $z$ values and form $\phi_{i,k}\in\R^d$ ($d=L+3$, $[t]_+=\max\{t,0\}$):
\begin{equation}
\begin{aligned}
 \phi_{i,k}=\bigl(&\relu{z_{i,k}-\kappa_0},\,\ldots,\,\relu{z_{i,k}-\kappa_L},\\
 &u_{i,k},\,r_{i,k}\bigr).
\end{aligned}
 \label{eq:features}
\end{equation}
Standardising $\phi_{i,k}$ by empirical mean $\mu$ and scale $\gamma$ (setting near-constant scales to one) yields the logistic disagreement score
\begin{equation}
 p_{i,k}=\sigma(\theta^{\mathsf T}\bar\phi_{i,k}),\quad
 \bar\phi_{i,k}=\bigl[1;\,(\phi_{i,k}-\mu)\oslash\gamma\bigr],
 \label{eq:predictor}
\end{equation}
where $\sigma$ is the sigmoid, $\oslash$ element-wise division, and $\theta\in\R^{d+1}$. Lower scores mean lower disagreement; for fixed $(\theta,\kappa,\mu,\gamma)$, write $p_{i,k}=f(\hist_{i,k})$.

\paragraph{Observable labels and fitting.}
To avoid gold labels, extra rollouts, and the compute cost of randomised forced completions, we compare earlier trial answers against the delivered answer at $j=T_i$. That is, each eligible checkpoint $k<j$ receives
\begin{equation}
 \widetilde d_{i,k}^{(j)}=\ind\{a_{i,k}\not\equiv a_{i,j}\},
 \label{eq:hard_labels}
\end{equation}
which equals the exact target $d_{i,k}\triangleq\ind\{a_{i,k}\not\equiv a_i^{\mathrm{ref}}\}$ when $j=K_i$ and a proxy label when $j<K_i$. Note that $k=j$ is excluded because self-agreement does not reveal endpoint agreement.

\begin{proposition}[Proxy-label discrepancy]
\label{prop:proxy}
Assume that answer matching is an equivalence relation. For an early delivery at $j<K_i$ and every earlier checkpoint $k<j$ with an extracted trial answer,
\begin{equation}
 \left|\widetilde d_{i,k}^{(j)}-d_{i,k}\right|
 \le \ind\{a_{i,j}\not\equiv a_i^{\mathrm{ref}}\}.
 \label{eq:proxy_bound}
\end{equation}
\end{proposition}
Proxy labels from an endpoint-matching exit are exact, whereas a disagreeing exit can corrupt that request's labels together (Appendix~\ref{app:proxy}).

We store raw states $v_{i,k}=(z_{i,k},u_{i,k},r_{i,k})$ and labels in $\mathcal D$, rebuild $\bar\phi(v)$ via~\eqref{eq:features}--\eqref{eq:predictor} at each refit, and pool exact and proxy examples in a ridge-logistic objective ($\lambda>0$):
\begin{equation}
\begin{aligned}
 \widehat\theta &= \argmin_{\theta\in\R^{d+1}}\Bigl\{\tfrac{\lambda}{2}\|\theta\|_2^2 \\
 &\quad +\sum_{(v,\widetilde d)\in\mathcal D}\!\bigl[\log(1+e^{\theta^{\mathsf T}\bar\phi(v)})-\widetilde d\,\theta^{\mathsf T}\bar\phi(v)\bigr]\Bigr\}.
\end{aligned}
 \label{eq:fit}
\end{equation}

\paragraph{Cold-start lifecycle and freezing.}
Under cold start, early exit stays disabled until completed requests satisfy minimum label-bearing request and per-class counts, triggering the first fit and enabling early exit. Thereafter, each request executes with a fixed snapshot of $(\theta,\kappa,\mu,\gamma)$ and threshold. After delivery, states and labels are appended and $(\kappa,\mu,\gamma,\theta)$ are refit causally on a fixed request cadence via~\eqref{eq:fit} (computing $(\kappa,\mu,\gamma)$ across all visited eligible states, including early exits). Once $N_{\mathrm{learn}}$ total served requests are reached and a fitted predictor exists, we freeze the tuple to stabilise scoring for threshold control. 
We then evaluate continual refitting (\method{}-cont.) in Section~\ref{sec:experiments}.

\subsection{Threshold selection given a learned predictor}
\label{sec:optimization}
\label{sec:threshold_structure}

Holding $f$ fixed, let $\eligible_i$ be the eligible nonterminal checkpoints of request~$i$. For threshold $b\in[0,b_{\max}]$ ($0<b_{\max}<1$), the first-hit rule stops at
\begin{equation}
 T_i(b)=\min\!\left(\{k\in\eligible_i:p_{i,k}\le b\}\cup\{K_i\}\right),
 \label{eq:first_hit}
\end{equation}
yielding observable delivered-score feedback
\begin{equation}
 q_i(b)=p_{i,T_i(b)}\,\ind\{T_i(b)<K_i\},
 \label{eq:feedback}
\end{equation}
with $q_i(b)=0$ at completion, i.e. zero terminal disagreement. 
With $J_f(b)=\E[\mathcal C_i(T_i(b))]$ and $G_f(b)=\E[q_i(b)]$, for $s^*\in(0,b_{\max}]$ we solve
\begin{equation}
 \min_{0\le b\le b_{\max}} J_f(b) \quad\text{s.t.}\quad G_f(b)\le s^*.
 \label{eq:threshold_problem}
\end{equation}
Since completions score zero and exits satisfy $p_{i,T_i(b)}\le b$, feasible thresholds may exceed $s^*$.

\begin{theorem}[Threshold ordering and optimal boundary]
\label{thm:threshold}
\label{prop:ordering}
For fixed $f$, suppose each trajectory has finitely many checkpoints and $\E[\mathcal C_i(K_i)]<\infty$. For $0\le b_1\le b_2\le b_{\max}$, every trajectory satisfies
\begin{equation}
\begin{aligned}
 T_i(b_2)&\le T_i(b_1),\qquad q_i(b_2)\ge q_i(b_1),\\
 \mathcal C_i(T_i(b_2))&\le\mathcal C_i(T_i(b_1)).
\end{aligned}
 \label{eq:ordering}
\end{equation}
Thus, $J_f$ is non-increasing and $G_f$ is non-decreasing. Let $b^*=\sup\{b\in[0,b_{\max}]\mid G_f(b)\le s^*\}$. If $G_f(b^*)\le s^*$, then $b^*$ solves~\eqref{eq:threshold_problem}.
\end{theorem}
Proofs and discontinuous cases appear in Appendix~\ref{app:structure}. 
At a continuous interior crossing, optimality reduces to $G_f(b^*)=s^*$.

\subsection{Online log-threshold controller and guarantees}
\label{sec:controller}
\label{sec:analysis}
\label{sec:bridge}

Since $G_f$ and the cost-minimising boundary $b^*$ in~\eqref{eq:threshold_problem} are unknown online, we adapt $\ell_i=\log b_i$ ($\ell_{\max}=\log b_{\max}$) after each early-exit-enabled request via relative error (step $\eta>0$, $b_1=s^*$):
\begin{equation}
 \ell_{i+1}=\min\!\left\{\ell_{\max},\,\ell_i+\eta\!\left(1-\frac{q_i}{s^*}\right)\right\}.
 \label{eq:controller}
\end{equation}
Feedback below $s^*$ relaxes $b_i$ multiplicatively while feedback above $s^*$ tightens it. 
Normalising the error by $s^*$ keeps $\eta$ scale-invariant across small targets, while preserving $0<b_i\le b_{\max}$ and holding $b_i$ fixed while early exit is disabled. 
For fixed $f$ and independent stationary requests, the uncapped increment has conditional mean $\E[\eta(1-q_i/s^*)\mid\hist_{i-1}]=\eta(1-G_f(b_i)/s^*)$, forming a constant-step Robbins--Monro~\citep{robbins1951stochastic} update targeting $G_f(b^*)=s^*$.

\begin{theorem}[Finite-stream delivered-score bound]
\label{thm:score}
Run~\eqref{eq:controller} with $0<s^*\le b_{\max}<1$, fixed $\eta>0$, and initialisation $b_1=s^*$. Re-index the first $N$ requests served with early exit enabled by $t=1,\ldots,N$, with feedback $q_t$ and threshold $b_t$. If $0\le q_t\le b_t$, as ensured by~\eqref{eq:feedback}, then for any request order and inter-request predictor refits,
\begin{equation}
 \frac{1}{N}\sum_{t=1}^{N}q_t \le s^*+\frac{b_{\max}-s^*}{N}.
 \label{eq:score_bound}
\end{equation}
\end{theorem}
Theorem~\ref{thm:score} holds distribution-free whenever early exit is enabled---both during predictor updates and after freezing---with $O(1/N)$ excess (Appendix~\ref{app:controller}). After freezing, Theorem~\ref{thm:tracking} (Appendix~\ref{app:tracking}) bounds average squared log-threshold error over $H$ stationary requests by $O((\eta H)^{-1}+\eta)$, and translates this to proximity to $J_f(b^*)$ under cost regularity. 
Under an exit-level calibration condition, score regulation further bounds expected terminal disagreement (Appendix~\ref{app:bridge}).

% ===== Section 5: experiments (R1 first, MATH -> MMLU-Pro -> GSM8K; concise ACL style) =====
\section{Experiments}
\label{sec:experiments}

\begin{table*}[t]
\centering
\footnotesize
\renewcommand{\arraystretch}{1.0}
\setlength{\tabcolsep}{2.5pt}
\begin{tabular}{@{}l rrr rrr rrr rrrr@{}}
\toprule
 & \multicolumn{3}{c}{\textbf{MATH}}
 & \multicolumn{3}{c}{\textbf{MMLU-Pro}}
 & \multicolumn{3}{c}{\textbf{GSM8K}}
 & \multicolumn{4}{c}{\textbf{Average}} \\
\cmidrule(lr){2-4}\cmidrule(lr){5-7}\cmidrule(lr){8-10}\cmidrule(lr){11-14}
Method & Acc$\uparrow$ & Dis$\downarrow$ & Cost$\downarrow$ & Acc$\uparrow$ & Dis$\downarrow$ & Cost$\downarrow$ & Acc$\uparrow$ & Dis$\downarrow$ & Cost$\downarrow$ & Acc$\uparrow$ & Dis$\downarrow$ & Spr$\downarrow$ & Cost$\downarrow$ \\
\midrule
\multicolumn{14}{l}{\textit{\textbf{DeepSeek-R1-Distill-Llama-8B}}} \\
Full & 79.73 & 0.00 & 1.000 & 58.23 & 0.00 & 1.000 & 90.98 & 0.00 & 1.000 & 76.31 & 0.00 & 0.00 & 1.000 \\
ES-CoT$^{\dagger}$ & 79.13 & 4.13 & 0.919 & 57.95 & 1.83 & 0.948 & 90.93 & 0.08 & 1.007 & 76.00 & 2.01 & 4.06 & 0.958 \\
\cmidrule(lr){1-14}
Static@$0.25B$ & 70.00 & 21.20 & 0.584 & 52.44 & 20.02 & \textbf{0.471} & 83.45 & 11.45 & 0.629 & 68.63 & 17.56 & 9.75 & \textbf{0.561} \\
CoDE-Stop$^{\dagger}$ & 74.73 & 11.73 & \underline{0.570} & 56.34 & 8.36 & \underline{0.609} & 88.60 & 4.14 & \textbf{0.554} & 73.23 & 8.08 & 7.59 & \underline{0.578} \\
LASER & 72.87 & 12.60 & \textbf{0.566} & \underline{57.03} & 5.32 & 0.691 & 89.34 & 3.44 & 0.568 & 73.08 & 7.12 & 9.16 & 0.608 \\
DEER & 76.80 & 6.80 & 0.670 & 56.93 & \underline{3.41} & 0.763 & 88.86 & 3.59 & \underline{0.566} & 74.19 & 4.60 & 3.39 & 0.666 \\
\cmidrule(lr){1-14}
\textbf{\method{}} & \textbf{78.19} & \textbf{2.96} & 0.707 & 56.98 & 4.43 & 0.715 & \textbf{89.67} & \textbf{2.66} & 0.604 & \textbf{74.95} & \underline{3.35} & \underline{1.77} & 0.676 \\
\textbf{\method{}-cont.} & \underline{78.15} & \underline{2.98} & 0.704 & \textbf{57.24} & \textbf{3.22} & 0.750 & \underline{89.42} & \underline{3.04} & 0.588 & \underline{74.93} & \textbf{3.08} & \textbf{0.24} & 0.681 \\
\midrule
\multicolumn{14}{l}{\textit{\textbf{Qwen3.5-9B}}} \\
Full & 93.00 & 0.00 & 1.000 & 81.44 & 0.00 & 1.000 & 92.80 & 0.00 & 1.000 & 89.08 & 0.00 & 0.00 & 1.000 \\
ES-CoT$^{\dagger}$ & 91.93 & 1.60 & 0.897 & 81.34 & 0.58 & 0.986 & 92.85 & 0.08 & 1.008 & 88.71 & 0.75 & 1.52 & 0.964 \\
\cmidrule(lr){1-14}
Static@$0.25B$ & 80.87 & 16.87 & 0.351 & 75.58 & 11.23 & 0.327 & 88.93 & 11.30 & 0.363 & 81.79 & 13.13 & 5.63 & 0.347 \\
CoDE-Stop$^{\dagger}$ & 89.33 & 6.07 & \underline{0.304} & 79.46 & 4.82 & 0.298 & 93.91 & 6.85 & \textbf{0.249} & 87.57 & 5.91 & 2.03 & \textbf{0.284} \\
LASER & 89.47 & 6.53 & \textbf{0.283} & \underline{81.04} & \underline{1.86} & 0.344 & 95.58 & 4.37 & 0.268 & 88.69 & 4.26 & 4.67 & \underline{0.298} \\
DEER & 91.52 & \underline{2.60} & 0.342 & \textbf{81.16} & \textbf{0.63} & 0.353 & \textbf{95.65} & 4.60 & \underline{0.255} & \textbf{89.44} & \textbf{2.61} & 3.97 & 0.317 \\
\cmidrule(lr){1-14}
\textbf{\method{}} & \textbf{91.61} & \textbf{2.57} & 0.351 & 80.54 & 2.36 & \underline{0.264} & 95.54 & \textbf{3.48} & 0.352 & \underline{89.23} & \underline{2.81} & \underline{1.12} & 0.322 \\
\textbf{\method{}-cont.} & \underline{91.60} & 2.60 & 0.348 & 80.28 & 2.97 & \textbf{0.248} & \underline{95.60} & \underline{3.66} & 0.331 & 89.16 & 3.08 & \textbf{1.06} & 0.309 \\
\bottomrule
\end{tabular}
\caption{\textbf{Main comparison across six workloads.} Acc and Dis are percentages; Cost is cold-start work / Full ($1.000$); Spr is disagreement spread ($\max-\min$, pp). \textbf{Bold} and \underline{underlined} mark best and second-best methods saving ${>}10\%$ average compute (below the rule). $^{\dagger}$Dev-tuned; protocol, exit rates, SDs, and CIs in Appendix~\ref{app:main_results}.}
\label{tab:main_results}
\end{table*}

\subsection{Experimental Setup}
\label{sec:exp_setup}

\paragraph{Models, Benchmarks, and Metrics.}
We evaluate \method{} on two open-weight reasoning models, \textbf{DeepSeek-R1-Distill-Llama-8B}~\citep{guo2025deepseekr1} and \textbf{Qwen3.5-9B}~\citep{qwen2026qwen35}, across three English benchmarks spanning competition mathematics, multi-domain reasoning, and grade-school maths: \textbf{MATH}~\citep{hendrycks2021math} (a $500$-item stratified held-out test subset disjoint from all development splits), \textbf{MMLU-Pro}~\citep{wang2024mmlupro}, and \textbf{GSM8K}~\citep{cobbe2021gsm8k}. 
We evaluate three primary metrics: \emph{Accuracy} measures correctness against gold answers; \emph{Terminal Disagreement} measures how often a delivered answer differs from uninterrupted full generation; and \emph{Serving Cost} measures serial GPU computation (prefill, reasoning, trial readouts, and checks) normalised by full generation (policy CPU overhead is negligible; Appendix~\ref{app:main_cpu}). To gauge risk consistency across tasks, we also report the cross-benchmark disagreement \emph{Spread}. Default \textbf{\method{}} starts cold without gold labels under a single score target ($s^*=2\%$) and freezes its predictor after $200$ requests; \textbf{\method{}-cont.} continues refitting throughout the stream. Full protocols and hyperparameters appear in Appendix~\ref{app:exp_setup}.

\paragraph{Baselines.}
We compare six shared-grid baselines using identical checkpoints, readouts, and references: \textbf{Full} (uninterrupted reasoning), \textbf{Static@$0.25B$} (quarter-budget cutoff), \textbf{ES-CoT}~\citep{mao2026escot} (stopping upon consecutive answer agreement), \textbf{CoDE-Stop}~\citep{hosseini2026codestop} (stopping via confidence dynamics), \textbf{LASER}~\citep{tang2026laser} (budget-aware confidence thresholding), and \textbf{DEER}~\citep{yang2025deer} (confidence-threshold early exit at its default threshold $\lambda=0.95$). Tuning rules and extended baselines (DEER sweeps, dev-tuned, warm transfer, and native transition-triggered DEER) appear in Appendix~\ref{app:main_results}.

\begin{figure*}[t]
\centering
\includegraphics[width=\textwidth]{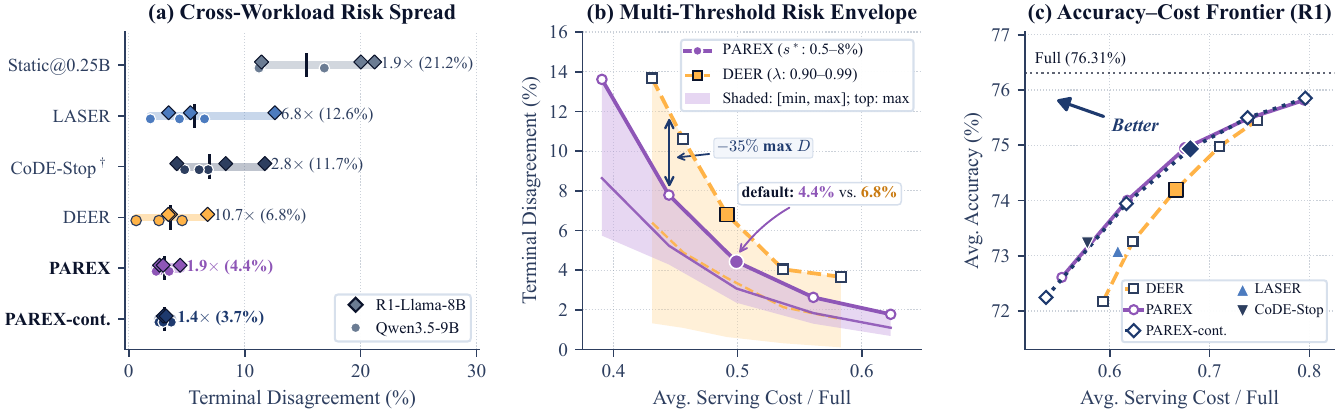}
\caption{\textbf{Cross-workload stability and efficiency--fidelity tradeoffs across all six benchmarks.} (a)~Terminal disagreement across all six workloads at default settings; bars span $[\min,\max]$ with mean ticks, $\max/\min$ ratios, and worst-case rates. (b)~Disagreement envelopes across five operating thresholds for \method{} ($s^* \in \{0.5\text{--}8\%\}$) and DEER ($\lambda \in [0.90,0.99]$); filled markers denote defaults and top curves mark the worst-case workload. (c)~Average accuracy vs.\ serving cost on DeepSeek-R1-Distill-Llama-8B across all benchmarks.}
\label{fig:main_overview}
\end{figure*}

\subsection{Main Results}
\label{sec:main_results}

\paragraph{Overall Performance.}
Table~\ref{tab:main_results} summarises results across all six model--benchmark workloads. Without gold labels or per-task tuning, default \method{} cuts average serving computation by $50\%$ (Cost $0.499$) across all six workloads while achieving $82.1\%$ accuracy and $3.1\%$ terminal disagreement---improving both average accuracy and fidelity over DEER ($81.8\%$, $3.6\%$) at comparable compute ($0.491$), whereas ES-CoT retains higher accuracy only by reducing cost by under $4\%$. The gains are most pronounced on DeepSeek-R1-Distill-Llama-8B, where traces are longer and trial confidences are noisier. There, \method{} outperforms DEER by $0.76$ accuracy points on average while cutting disagreement by over a quarter ($3.35\%$ vs.\ $4.60\%$), led by clear fidelity gains on MATH ($2.96\%$ vs.\ $6.80\%$) and GSM8K ($2.66\%$ vs.\ $3.59\%$). On Qwen3.5-9B, \method{} cuts serving cost by nearly $70\%$ while slightly exceeding uninterrupted Full accuracy on average, matching DEER's mean accuracy and disagreement on MATH and surpassing Full on GSM8K. This confirms that early exit can curb overthinking and that task accuracy and endpoint preservation are distinct objectives. Freezing after $200$ requests is a stable default because continual refitting slightly increases disagreement on five of six workloads; on noisier R1 MMLU-Pro streams, however, \method{}-cont.\ halves arrival-order variability, compresses R1 spread to $0.24$\,pp, and improves all three average metrics over DEER (paired confidence intervals in Appendix~\ref{app:main_paired}).

\begin{figure*}[t]
\centering
\includegraphics[width=\textwidth]{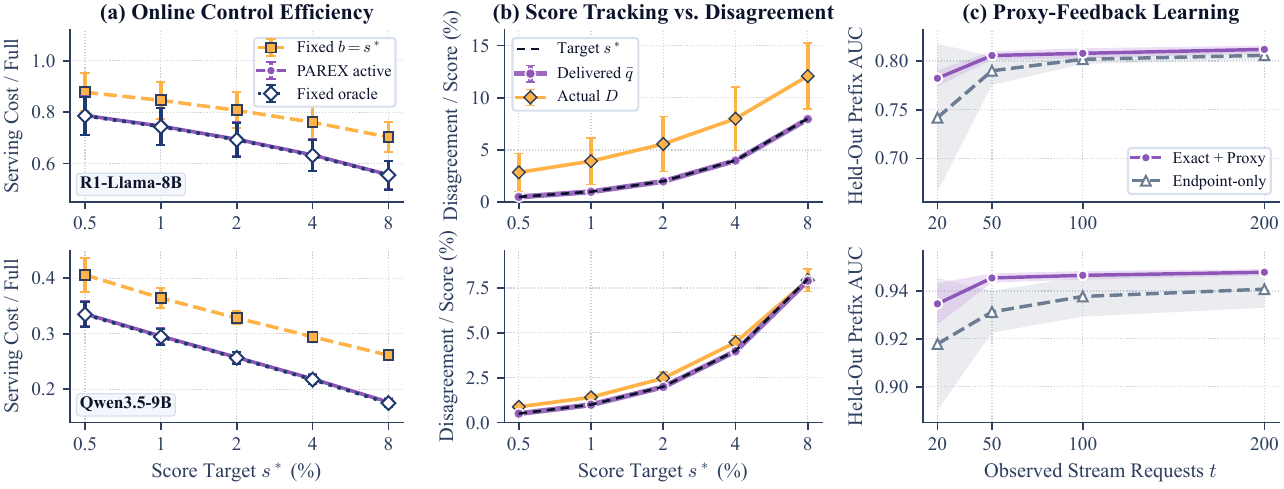}
\caption{\textbf{Controlled ablation of \method{}'s online controller and proxy feedback on MMLU-Pro} (top: R1-Llama-8B; bottom: Qwen3.5-9B). (a)~Serving cost under a shared frozen predictor comparing active control against fixed $b=s^*$ and a retrospective fixed-threshold oracle. (b)~Average delivered score $\bar q$ and realised terminal disagreement $D$ across score targets $s^*$. (c)~Held-out prefix AUC of matched-exposure shadow predictors trained with and without early-exit proxy labels; shaded bands show $\pm 1$ SD across five serving orders.}
\label{fig:mechanisms}
\end{figure*}

\paragraph{Comparison with Early-Exit Baselines.}
Table~\ref{tab:main_results} and Fig.~\ref{fig:main_overview}(a) illustrate why training-free stopping heuristics struggle to generalise across models and task difficulties. Static truncation (\textbf{Static@$0.25B$}) cuts generation indiscriminately, severely degrading both fidelity and accuracy on complex problems. Conversely, consistency-based \textbf{ES-CoT} preserves endpoint answers closely but triggers too conservatively to yield meaningful speedups. Dynamic heuristics (\textbf{CoDE-Stop} and \textbf{LASER}) recover substantial compute, yet even with development tuning they suffer steep disagreement spikes on harder reasoning workloads such as R1 MATH. DEER is the strongest baseline, but a single raw cutoff carries no portable risk meaning: its default threshold becomes overly conservative on Qwen MMLU-Pro, spending extra compute for sub-percent disagreement, while leaking $6.8\%$ disagreement and losing nearly three accuracy points on R1 MATH.

\paragraph{Cross-Workload Stability and Single-Dial Control.}
A central advantage highlighted by Fig.~\ref{fig:main_overview}(a) is \method{}'s stability across both models and all three benchmarks. Whereas every heuristic baseline drifts widely as model calibration and task difficulty change, replacing raw cutoffs with a single predicted-disagreement target ($s^*=2\%$) keeps realised delivered scores tightly regulated beneath the target (zero violations of Theorem~\ref{thm:score}), clusters all six workloads inside a narrow disagreement band, compresses cross-workload spread nearly threefold relative to DEER ($2.1$ vs.\ $6.2$\,pp; nearly sixfold for \method{}-cont.), and caps worst-case disagreement at $4.4\%$ versus $6.8\%$.
Sweeping this single dial across five target levels (Fig.~\ref{fig:main_overview}b--c) yields smooth, monotonic compute--preservation control on every stream: at comparable serving costs, \method{} cuts worst-case disagreement by roughly $30$--$35\%$ compared with DEER and dominates DEER across the R1 accuracy--efficiency frontier, gaining $0.74$ accuracy points over DEER at $\lambda=0.925$ while using less compute. Although neither family dominates every individual point (for example, DEER remains competitive in the ultra-low-disagreement regime of Qwen MMLU-Pro), \method{} consistently delivers tighter cross-model and cross-dataset protection without per-task retuning (per-cell frontiers in Appendix~\ref{app:main_results}).

\subsection{Mechanism Analysis and Ablation Study}
\label{sec:ablation}

To understand how each component drives these results, we run controlled ablations on MMLU-Pro holding recorded trajectories and splits fixed (full protocols and tables in Appendix~\ref{app:mechanism_details}).

\paragraph{Online Control vs.\ Fixed Thresholding.}
Holding one learned predictor fixed per $5{,}000$-request evaluation stream, Fig.~\ref{fig:mechanisms}(a) compares \method{}'s active log-threshold controller against a naive fixed threshold ($b=s^*$) and a retrospective fixed-threshold oracle minimising cost under the same score constraint. Since completions contribute zero score and accepted early exits score below the threshold, setting $b=s^*$ leaves most of the score budget unused and forfeits substantial compute savings. Active control automatically relaxes the threshold to reclaim this slack, cutting serving cost by $14\%$ on R1 and $22\%$ on Qwen at $s^*=2\%$ while tracking the retrospective oracle within $0.25$\,pp across all five targets. Fig.~\ref{fig:mechanisms}(b) further separates score regulation from calibration: delivered scores $\bar q$ track $s^*$ tightly on both models, whereas actual disagreement $D$ aligns closely with $\bar q$ on well-calibrated Qwen but lies higher on R1, where low scores underestimate disagreement.

\paragraph{Learning from Observable Proxy Feedback.}
Because stopping policies alter visible prefixes, we first isolate proxy supervision with two non-acting shadow predictors on identical visible trajectories, contrasting completed-endpoint plus early-exit proxy labels against completed endpoints alone. Reusing early-exit comparisons doubles to triples supervision without extra rollouts, satisfies Proposition~\ref{prop:proxy} with zero violations, accelerates early adaptation, and sharply cuts variance on both models (Fig.~\ref{fig:mechanisms}c); by freezing, ranking and matched-disagreement gains persist on low-noise Qwen while concentrating early on noisier R1 (Appendix~\ref{app:mech_feedback}). In full five-target closed-loop sweeps ($s^* \in \{0.5\text{--}8\%\}$, five orders, three rotations; Table~\ref{tab:app_closed_proxy}), \emph{Endpoint-only} starves refits before freezing ($3.9$ vs.\ $15.9$ on Qwen; $8.7$ vs.\ $18.7$ on R1 at $s^*=2\%$); proxy labels cut matched-disagreement cost by $2.2$--$3.0$\,pp on Qwen ($5/5$ orders at $D=2\%$, SD $0.024{\to}0.002$) and $0.2$--$0.8$\,pp on R1, matching Proposition~\ref{prop:proxy}. Extending exact-only cold start to $50$--$200$ completions never offsets its upfront cost even over $5{,}000$ requests: \emph{Exact+Proxy} stays $1.2$--$2.9$\,pp cheaper on Qwen and $1.0$--$2.6$\,pp cheaper on R1 at matched disagreement, cuts disagreement at matched cost, and saves $1.8$--$13.1$\,pp over $1{,}000$ requests.

\paragraph{Trajectory Cues and Operational Robustness.}
Under the same matched-exposure protocol, augmenting trial confidence with reasoning progress and answer persistence consistently improves prefix ranking, probability calibration, and matched-disagreement serving cost on both models (Appendix~\ref{app:mech_features}). Progress provides the largest single gain by contextualising confidence with remaining budget, while persistence adds complementary stability. Finally, sensitivity studies (Appendix~\ref{app:mech_sens}) show that varying the controller step size fivefold leaves overall cost and accuracy virtually unchanged, smoothly trading faster initial ramp-up against mild steady-state threshold jitter in line with Theorem~\ref{thm:tracking}. Likewise, varying checkpoint spacing moves predictably along the cost--disagreement frontier while keeping readout overhead within $0.5\%$--$2.5\%$ of full generation.

% ===== Section 6: related work =====
\section{Related Work}
\label{sec:related}

\paragraph{Efficient Reasoning and Inference-Time Early Exit.}
Test-time scaling improves reasoning accuracy through extended chain-of-thought generation~\citep{wei2022cot,wang2023selfconsistency,snell2024scaling,guo2025deepseekr1}, but frequently induces overthinking and redundant compute~\citep{chen2025overthinking,sui2025survey}. Post-training approaches shorten traces via length-penalised reinforcement learning or distillation~\citep{aggarwal2025l1,kang2025c3ot,ma2025cotvalve,xia2025tokenskip}, while budget-forcing prompts constrain generation externally~\citep{muennighoff2025s1}. Closer to our setting, training-free early-exit methods terminate reasoning mid-trace using trial-answer confidence~\citep{yang2025deer}, confidence dynamics~\citep{hosseini2026codestop}, answer consistency~\citep{fu2025dynasor,mao2026escot}, or load-aware threshold rules~\citep{tang2026laser}. Learned stopping methods train offline probes or cost-aware classifiers with gold correctness labels and offline risk calibration~\citep{zhang2025probe,dong2026learnstop}. In contrast, \method{} requires neither model retraining nor gold labels, learning online from answer comparisons to replace brittle raw cutoffs with a single score target.

\paragraph{Online Risk Control and Conformal Stopping.}
Our threshold controller connects closely to conformal risk control~\citep{angelopoulos2024crc}, adaptive conformal inference (ACI)~\citep{gibbs2021aci}, and online rolling risk control~\citep{feldman2023rolling}, which adapt scalar thresholds via sequential feedback to achieve distribution-free long-run guarantees, as well as token-level conformal early exiting in CALM~\citep{schuster2022calm} and offline validation-calibrated reasoning budgets in Conformal Thinking~\citep{wang2026conformal}. A key structural difference separates \method{} from standard ACI and online risk control: those frameworks assume the true loss is revealed after every decision, whereas early exit leaves the uninterrupted endpoint, and therefore true terminal disagreement, unobserved whenever the service exits early. \method{} addresses this by regulating observable delivered-score feedback with a finite-stream guarantee (Theorem~\ref{thm:score}) while keeping calibration explicit as a separate bridge (Appendix~\ref{app:bridge}).

\paragraph{Partial Feedback and Apple Tasting.}
Because full completion reveals exact endpoint comparisons at full cost whereas early exit saves compute without revealing the reference, our serving loop exhibits an apple-tasting feedback asymmetry~\citep{helmbold2000apple,raman2024apple}. Rather than paying for forced completions to harvest labels, \method{} reuses intermediate trial answers as proxy labels whose corruption is bounded by delivery disagreement (Proposition~\ref{prop:proxy}).

% ===== Section 7: conclusion =====
\section{Conclusion}
\label{sec:conclusion}

We studied inference-time early exit for sequential reasoning services to preserve uninterrupted endpoint answers using only observable service feedback. We introduced \method{}, a gold-free framework with frozen base-model weights that combines a compact trajectory predictor trained on pooled exact and proxy answer comparisons with an online log-threshold controller targeting a user-specified score budget $s^*$. Theoretically, we established pathwise ordering and fixed-threshold optimality, a distribution-free finite-stream bound on average delivered scores across predictor updates, and a per-request bound on proxy-label discrepancy. Empirically, across DeepSeek-R1-Distill-Llama-8B and Qwen3.5-9B on MATH, MMLU-Pro, and GSM8K, \method{} cuts average serving computation roughly in half while improving average accuracy and endpoint preservation over fixed confidence thresholding and compressing cross-workload disagreement spread nearly threefold. Controlled ablations confirm that online control nearly matches retrospective fixed-threshold optimisation, proxy comparisons accelerate cold-start adaptation, and trajectory progress and persistence strengthen confidence alone.

% ===== Mandatory ACL Limitations and Ethics (outside 8-page limit) =====
\section*{Limitations}

\paragraph{Model scale and task scope.}
Our experiments evaluate two 8B--9B open-weight reasoning models from distinct families (DeepSeek-R1-Distill-Llama-8B and Qwen3.5-9B) with contrasting calibration behaviours across English math and multi-domain reasoning benchmarks. Evaluating counterfactual endpoint disagreement across all early-exit checkpoints required recording dense 256-token branched trajectories over $6{,}819$ test items and three budgets per model. Although \method{} operates purely on six black-box scalar features and its theoretical guarantees (Proposition~\ref{prop:proxy}, Theorems~\ref{thm:threshold} and~\ref{thm:score}) are independent of parameter count, empirically verifying compute--fidelity tradeoffs on larger models (14B--32B+), non-English tasks, and open-ended generation tasks where exact answer equivalence is harder to check (such as free-form coding or synthesis) remains important future work.

\paragraph{Score regulation versus empirical calibration.}
Theorem~\ref{thm:score} bounds average \emph{predicted} disagreement $\bar q$, whereas realised terminal disagreement $D$ depends on exit-level calibration (Appendix~\ref{app:bridge}). As our R1-Llama-8B results show, under-prediction in low-score regions can push realised $D$ above $s^*$, and higher exit disagreement raises correlated proxy noise during learning.

\paragraph{Evaluation protocol and workload stationarity.}
Primary serving cost reconstructs serial GPU work from fixed recorded trajectories rather than measuring live multi-tenant batched latency, although measured policy CPU overhead is negligible ($<0.002$\,pp; Appendix~\ref{app:main_cpu}). Our proxy-feedback ablations cover matched-exposure shadows, five-target closed-loop replays, and extended exact-only cold starts ($N_{\mathrm{cold}} \in \{50, 100, 200\}$), while leaving active exploration policies (such as intermittent forced completions under drift) to future work. Finally, while \method{}-cont.\ shows promise on noisy streams, evaluating non-stationary cross-domain shifts remains future work.

\section*{Ethical Considerations}

All experiments use publicly available open-weight models and standard English academic benchmarks (MATH, MMLU-Pro, and GSM8K) within their intended research terms (licences detailed in Appendix~\ref{app:exp_setup}), containing no personally identifiable or sensitive information. By reducing redundant reasoning computation without modifying model weights, \method{} can lower inference energy consumption and serving costs. Conversely, because early exit terminates reasoning before full verification and inherits any errors or biases of the base model, premature exits can silently alter answers relative to uninterrupted generation; in safety-critical or high-stakes deployments, practitioners should therefore audit endpoint calibration on domain data rather than relying solely on predicted disagreement scores.

\section*{Acknowledgements}

This work was supported in part by the EU Horizon projects TERRA (Grant Agreement No.~101189962) and ELLIE (Grant Agreement No.~101178099).

\bibliography{references}

\clearpage
\appendix

% ===== Appendix A: end-to-end serving procedure and implementation details =====
\section{End-to-End Serving Procedure and Implementation Details}
\label{app:algorithm}
\label{sec:algorithm}

Algorithm~\ref{alg:method} details the serving loop integrating predictor learning (Section~\ref{sec:predictor}), causal normalisation, the startup criterion, bounded fitting, and the log-threshold controller (Section~\ref{sec:controller}).

\begin{algorithm*}[t]
\caption{Answer-preserving early exit from observable service feedback}
\label{alg:method}
\small
\begin{algorithmic}[1]
\Require Fixed model, readout prompt, and checker; score target $s^*$; cap $b_{\max}$;
step $\eta$; fitting schedule; startup criterion; learning horizon $N_{\mathrm{learn}}$
\State Initialise empty example and visited-state stores, unfitted predictor,
early exit disabled, and $\ell \gets \log s^*$
\For{each request $i$}
  \State Snapshot $(\theta,\kappa,\mu,\gamma)$, the early-exit flag, and $b \gets e^\ell$;
  initialise observed answer history
  \For{each reached checkpoint $k$}
    \State Elicit trial answer $a_{i,k}$ and confidence $C_{i,k}$ on a branch;
    update visible answer history
    \If{$k$ is the endpoint $K_i$}
      \State Deliver $a_i^{\mathrm{ref}}$; set $T_i \gets k$, $q_i \gets 0$;
      \textbf{break}
    \EndIf
    \If{a trial answer is extracted}
      \State Record raw state $(z_{i,k}, u_{i,k}, r_{i,k})$ via~\eqref{eq:z}
      \If{the snapshotted early-exit flag is enabled}
        \State Compute $\phi_{i,k}$ and $p_{i,k}$ via~\eqref{eq:features}--\eqref{eq:predictor} using the snapshotted $(\theta,\kappa,\mu,\gamma)$
        \If{$p_{i,k} \le b$}
          \State Deliver $a_{i,k}$; set $T_i \gets k$, $q_i \gets p_{i,k}$;
          \textbf{break}
        \EndIf
      \EndIf
    \EndIf
    \State Continue the untouched reasoning trajectory
  \EndFor
  \If{learning is still active}
    \State Store raw states from all visited nonterminal checkpoints with extracted answers, including an early-delivery checkpoint
    \State Add comparison labels~\eqref{eq:hard_labels} for eligible checkpoints $k<T_i$
    \State Trigger the first fit when startup data requirements hold;
    thereafter, trigger refits after each prescribed number of new label-bearing requests
    \If{a fit is triggered}
      \State Recompute $\kappa$, rebuild features and $(\mu,\gamma)$ from stored raw states,
      and fit $\theta$ on labelled examples via~\eqref{eq:fit}
      \State Enable early exit after the first fit
    \EndIf
    \State End the learning phase once $i \ge N_{\mathrm{learn}}$ and a fitted predictor exists
  \EndIf
  \If{the snapshotted early-exit flag was enabled}
    \State $\ell \gets \min\{\log b_{\max},\, \ell + \eta(1 - q_i/s^*)\}$
  \EndIf
\EndFor
\end{algorithmic}
\end{algorithm*}

\paragraph{Readout and fitting protocol.}
On a periodic grid with spacing $\Delta$, checkpoint 0 reads an answer from the input prefix before reasoning tokens are generated. Further readouts occur at $\Delta,2\Delta,\ldots$, with a terminal readout at natural termination or budget exhaustion. A run reaching 8,192 tokens with $\Delta=512$ has 16 nonterminal readouts at $0,512,\ldots,7680$ and one terminal readout at 8,192.

A label-bearing request contributes at least one comparison label. The default first fit requires ten such requests and at least five examples from each label class; subsequent fits occur after every ten additional label-bearing requests. We set $N_{\mathrm{learn}}=200$, counting all served requests. Default \method{} freezes once this horizon is reached and a fitted predictor exists; the continual-refitting variant (\method{}-cont.) keeps refitting on that cadence beyond $N_{\mathrm{learn}}$ while preserving Theorem~\ref{thm:score}.

\paragraph{Optimisation and normalisation details.}
At each refit, the internal confidence breakpoints $\kappa = (\kappa_1, \dots, \kappa_L)$ are computed as the empirical quantiles at levels $1/(L+1), \dots, L/(L+1)$ of the observed $z$ values across all visited nonterminal checkpoints with extracted answers (including observed early-exit states); the feature vectors~\eqref{eq:features}, empirical mean $\mu$, and scale vector $\gamma$ (empirical standard deviation with values below $10^{-6}$ replaced by one) are then recomputed consistently from the stored raw $(z, u, r)$ tuples. In our implementation, $\epsilon = 10^{-6}$ (so $z_{i,k} \in [0, 6]$) and $L = 3$ ($d = 6$, using the quartiles $Q_{25\%}, Q_{50\%}, Q_{75\%}$). Given $(\kappa, \mu, \gamma)$, the strictly convex ridge-logistic objective~\eqref{eq:fit} is minimised in standardised coordinates via Newton steps with backtracking line search, warm-starting each refit from the previous parameter vector.

\subsection{Computation cost and overhead}
\label{app:cost_accounting}

\paragraph{Within-request cost.}
For request $i$, let $c_i^{\mathrm{prefill}}$ denote input prefill cost, $c_i^{\mathrm{reason}}(k)$ cumulative reasoning cost through checkpoint $k$, and $c_{i,m}^{\mathrm{read}}$ and $c_{i,m}^{\mathrm{dec}}$ the readout and checkpoint-decision costs at checkpoint $m$, respectively. Readout cost covers the executed branch operations, including answer prompting, decoding, and state restoration. Decision cost includes answer comparisons and predictor scoring, with $c_{i,K_i}^{\mathrm{dec}}=0$. Then
\begin{equation}
\begin{aligned}
 \mathcal C_i(k)
   &= c_i^{\mathrm{prefill}}
    + c_i^{\mathrm{reason}}(k) \\
   &\quad + \sum_{m=0}^{k}
     \bigl(c_{i,m}^{\mathrm{read}}
           + c_{i,m}^{\mathrm{dec}}\bigr).
\end{aligned}
 \label{eq:cost_components}
\end{equation}
For a fixed readout and scoring protocol, all components are nonnegative, and continuing a run adds reasoning and checkpoint work. This yields the monotonicity used in Section~\ref{sec:optimization}.

\paragraph{Full-run baseline.}
The full-run baseline performs only the terminal readout and incurs $c_i^{\mathrm{prefill}}+c_i^{\mathrm{reason}}(K_i) +c_{i,K_i}^{\mathrm{read}}$. A monitored run that reaches $K_i$ additionally incurs the cost of intermediate readouts and decisions. Consequently, $\mathcal C_i(K_i)$ describes completion under the monitoring protocol, while the baseline omits intermediate monitoring costs. Stream-level accounting includes all served requests, including those completed during startup.

\paragraph{Post-delivery overhead.}
Label construction, predictor refitting, and threshold updates occur after delivery and contribute overhead beyond $\mathcal C_i(T_i)$. The threshold analysis in Section~\ref{sec:optimization} holds the predictor and readout protocol fixed and concerns within-request cost. The serving loop reuses trial answers for persistence features and post-delivery labels. Scoring takes $O(d)$ arithmetic per checkpoint; maintaining persistence and comparison labels across $M_i$ visited checkpoints requires at most $O(M_i^2)$ checker calls. Predictor refitting is restricted to the initial learning phase for default \method{} (or continues on the same cadence for \method{}-cont.). The experimental protocol specifies the units and components included in each reported cost metric.

% ===== Appendix B: proofs and scope =====
\section{Proofs and Scope of the Stopping Analysis}
\label{app:proofs}

\subsection{Proxy-label discrepancy}
\label{app:proxy}

\paragraph{Proof of Proposition~\ref{prop:proxy}.}
If $a_{i,j} \equiv a_i^{\mathrm{ref}}$, symmetry and transitivity of $\equiv$ imply that the equivalence classes of $a_{i,j}$ and $a_i^{\mathrm{ref}}$ coincide. Every earlier answer $a_{i,k}$ therefore matches either both or neither, so $\widetilde d_{i,k}^{(j)} = d_{i,k}$. Otherwise the right-hand side of~\eqref{eq:proxy_bound} equals one, which trivially bounds the absolute difference between two binary values. \qed

Because proxy labels from one request share the reference $a_{i,j}$, their errors are correlated within a request rather than independent noise.

\subsection{Accuracy and reference agreement}
\label{app:accuracy}

Let $Y(a) \in \{0,1\}$ indicate whether answer $a$ is correct against the gold label. For any stopping policy, if matching answers have the same correctness judgement ($a \equiv a' \implies Y(a)=Y(a')$), then
\begin{equation}
 \left|\E[Y(a_{i,T_i})]
       - \E[Y(a_i^{\mathrm{ref}})]\right|
 \le \E[D_i(T_i)].
 \label{eq:accuracy_relation}
\end{equation}
On an endpoint delivery ($T_i = K_i$), the delivered and reference answers coincide. On an early delivery matching the reference, their correctness agrees by assumption. In both cases $|Y(a_{i,T_i}) - Y(a_i^{\mathrm{ref}})| = 0$, while a disagreeing early delivery differs by at most one. Hence $|Y(a_{i,T_i}) - Y(a_i^{\mathrm{ref}})| \le D_i(T_i)$ pathwise, and taking expectations with Jensen's inequality gives~\eqref{eq:accuracy_relation}.

\subsection{Threshold-family optimum}
\label{app:structure}

\paragraph{Pathwise ordering in Theorem~\ref{thm:threshold}.}
Checkpoints qualifying under $b_1$ also qualify under $b_2 \ge b_1$, so $T_i(b_2) \le T_i(b_1)$, and nondecreasing cumulative cost~\eqref{eq:request_cost} gives $\mathcal C_i(T_i(b_2)) \le \mathcal C_i(T_i(b_1))$. If $T_i(b_2) = T_i(b_1)$, their feedback coincides. If $T_i(b_2) < T_i(b_1)$, then $p_{i,T_i(b_2)} > b_1$ (otherwise $b_1$ would have stopped at $T_i(b_2)$), whereas $q_i(b_1)$ is at most $b_1$ or zero at the endpoint. Hence $q_i(b_2) \ge q_i(b_1)$. Taking expectations yields nonincreasing $J_f$ and nondecreasing $G_f$. \qed

For a fixed request, define the strict-boundary stopping rule
\[
 T_i(b^-) = \min\!\left(\{k \in \eligible_i : p_{i,k} < b\} \cup \{K_i\}\right),
\]
with expected feedback $G_f(b^-)$ and cost $J_f(b^-)$.

\begin{lemma}[One-sided continuity]
\label{lem:continuity}
Under finitely many checkpoints almost surely, nonnegative nondecreasing cost $\mathcal C_i(k) \ge 0$, and $\E[\mathcal C_i(K_i)] < \infty$, $G_f$ and $J_f$ are right-continuous. Their left limits for $b > 0$ are $G_f(b^-)$ and $J_f(b^-)$.
\end{lemma}
\begin{proof}
Fix a trajectory and let $b_n \downarrow b$. Because the trajectory contains finitely many eligible checkpoints, eventually no score lies in $(b, b_n]$, so $T_i(b_n) = T_i(b)$ and both feedback and cost coincide. Similarly, for $b > 0$ and $b_n \uparrow b$ with $b_n < b$, eventually every score strictly below $b$ is accepted while no score equal to $b$ is accepted, giving $T_i(b_n) = T_i(b^-)$. Since $0 \le q_i(\cdot) \le 1$ and $0 \le \mathcal C_i(\cdot) \le \mathcal C_i(K_i)$ with $\E[\mathcal C_i(K_i)] < \infty$, dominated convergence yields both assertions.
\end{proof}

\paragraph{Boundary optimality and discontinuities.}
At $b = 0$, qualifying early exits and endpoints both score zero, so $G_f(0) = 0 < s^*$ and the feasible set $\{b \in [0, b_{\max}] : G_f(b) \le s^*\}$ is nonempty. By the monotonicity established above, this feasible set is a downward-closed interval, and right-continuity at $0$ (Lemma~\ref{lem:continuity}) guarantees $b^* > 0$.

If $G_f(b^*) \le s^*$, then every feasible $b$ satisfies $b \le b^*$ and hence $J_f(b) \ge J_f(b^*)$ by the monotonicity above, establishing optimality (including the cap case $G_f(b_{\max}) \le s^*$). If instead $G_f(b^*) > s^*$, choose feasible thresholds $b_n \uparrow b^*$ with $b_n < b^*$. Lemma~\ref{lem:continuity} gives $G_f(b^{*-}) = \lim_n G_f(b_n) \le s^*$ and $J_f(b^{*-}) = \lim_n J_f(b_n)$, which by monotonicity equals the infimum of $J_f(b)$ over all feasible non-strict thresholds; the strict-boundary rule $T_i(b^{*-})$ attains this limit (including when a jump over $s^*$ occurs at $b_{\max}$). Finally, on any finite candidate grid containing at least one feasible threshold, finiteness guarantees a largest feasible grid point, which minimises cost on that grid by the same ordering. \qed

Note that the online controller implements the non-strict rule $p_{i,k} \le b_i$ and can fluctuate across a discontinuity; Theorem~\ref{thm:threshold} characterises the deterministic constant-threshold family rather than randomised threshold mixtures.

\subsection{The implemented capped log update}
\label{app:controller}

Index the first $N$ controller updates by $t$, with per-step clipping slack and cumulative sum:
\begin{equation}
\begin{aligned}
 \rho_t &= \relu{\ell_t + \eta(1 - q_t/s^*) - \ell_{\max}}, \\
 \Lambda_N &= \sum_{t=1}^{N}\rho_t.
\end{aligned}
 \label{eq:clipping}
\end{equation}

\begin{lemma}[Invariant interval without a lower projection]
\label{lem:invariant}
For $0 < s^* \le b_{\max}$ and fixed $\eta > 0$, let
\[
 \underline\ell = \log s^* - \eta\left(\frac{b_{\max}}{s^*} - 1\right).
\]
Set $I=[\underline\ell,\ell_{\max}]$.
If $\ell_1 \in [\underline\ell, \ell_{\max}]$ and $0 \le q_t \le e^{\ell_t}$ for all $t \ge 1$, then the update~\eqref{eq:controller} maintains $\ell_t \in [\underline\ell, \ell_{\max}]$ for all $t \ge 1$.
\end{lemma}
\begin{proof}
The upper bound $\ell_t \le \ell_{\max}$ is immediate from the cap. Assume $\ell_t \in [\underline\ell, \ell_{\max}]$. If $\ell_t < \log s^*$, then $q_t \le e^{\ell_t} < s^*$, so the uncapped update strictly increases $\ell_t$ above $\underline\ell$, and capping at $\ell_{\max} \ge \log s^* \ge \underline\ell$ preserves the lower bound. If $\ell_t \ge \log s^*$, then $q_t \le e^{\ell_t} \le b_{\max}$ gives
\[
 \ell_t + \eta\!\left(1 - \frac{q_t}{s^*}\right)
 \ge \log s^* + \eta\!\left(1 - \frac{b_{\max}}{s^*}\right)
 = \underline\ell,
\]
and capping at $\ell_{\max} \ge \underline\ell$ again preserves $\ell_{t+1} \ge \underline\ell$. Induction completes the proof.
\end{proof}

\paragraph{Proof of Theorem~\ref{thm:score}.}
Write the capped recursion~\eqref{eq:controller} as $\ell_{t+1} - \ell_t = \eta(1 - q_t/s^*) - \rho_t$. Summing over $t = 1, \dots, N$ and rearranging gives the exact finite-stream identity
\begin{equation}
 \sum_{t=1}^{N}q_t
   = N s^* - \frac{s^*}{\eta}(\ell_{N+1} - \ell_1)
       - \frac{s^*}{\eta}\Lambda_N.
 \label{eq:identity}
\end{equation}
Every early exit satisfies $q_t \le b_t = e^{\ell_t}$ and every endpoint yields $q_t = 0$, so Lemma~\ref{lem:invariant} implies $\ell_{N+1} \ge \underline\ell$. Since $\Lambda_N \ge 0$, for any starting $\ell_1 \in [\underline\ell, \ell_{\max}]$,
\begin{equation}
 \frac{1}{N}\sum_{t=1}^{N} q_t
 \le s^* + \frac{s^*}{\eta N}(\ell_1 - \underline\ell).
 \label{eq:general_score_bound}
\end{equation}
Substituting $\ell_1 = \log s^*$ yields $\frac{s^*}{\eta}(\log s^* - \underline\ell) = b_{\max} - s^*$, proving~\eqref{eq:score_bound}. \qed

This derivation requires no distributional assumptions and applies both while the predictor is updating and after the learning phase ends, provided each exit uses the threshold active for that request. If $M$ total requests include $N$ updates with early exit enabled and $M - N$ requests with early exit disabled (which contribute zero feedback), the all-request average score is at most $(N/M)s^* + (b_{\max} - s^*)/M$ when $N > 0$ and zero when $N = 0$, while all compute incurred with early exit disabled remains charged in the total serving cost (Section~\ref{sec:cost}). Moreover, because $\ell_t$ remains bounded in $[\underline\ell, \ell_{\max}]$, the boundary term in~\eqref{eq:identity} vanishes at rate $O(1/N)$; hence $\Lambda_N/N\to0$ implies $N^{-1}\sum_{t=1}^{N}q_t\to s^*$. If instead $\liminf_{N\to\infty}\Lambda_N/N>0$, then $\limsup_{N\to\infty}N^{-1}\sum_{t=1}^{N}q_t<s^*$.

\subsection{Independent requests and fixed-step tracking}
\label{app:tracking}

Condition on the service history when the predictor is frozen and hold $(\theta,\kappa,\mu,\gamma)$ fixed. Index the next $H$ requests by $h=1,\ldots,H$; let $\hist_{h-1}$ denote the full service history prior to post-freeze request $h$ (with $\hist_0$ the history at freezing), and denote the post-freeze log thresholds by $\ell_h$ (with $b_h=e^{\ell_h}$), starting at $\ell_{\mathrm{frz}}\in I$ without resetting to $\log s^*$. Assume these requests are independent draws from a stationary workload. All expectations below condition on $\hist_0$. With $g(\ell)=G_f(e^\ell)$, predictability of $b_h$ gives
\begin{align*}
 \E[q_h\mid\hist_{h-1}]&=G_f(b_h),\\
 \E[\mathcal C_h(T_h(b_h))\mid\hist_{h-1}]&=J_f(b_h).
\end{align*}
No independence among checkpoints within a request is required.

\begin{theorem}[Fixed-step tracking and conditional cost proximity]
\label{thm:tracking}
Under this setting, suppose $b^*\in(0,b_{\max})$, $G_f(b^*)=s^*$, and $G_f$ is continuous at $b^*$. Let $\ell^*=\log b^*\in I$. Assume that, for all $\ell\in I$,
\begin{equation*}
 (\ell-\ell^*)\bigl(g(\ell)-s^*\bigr)
 \ge\nu s^*(\ell-\ell^*)^2
\end{equation*}
for some $\nu>0$, with $0<2\eta\nu<1$. Define the second-moment bound over a fresh request by
\begin{equation*}
 V=\sup_{\ell\in I}\E\!\left[\left(1-\frac{q_h(e^\ell)}{s^*}\right)^2\right].
\end{equation*}
Then, for any initial $\ell_{\mathrm{frz}}\in I$,
\begin{equation}
 \frac1H\sum_{h=1}^{H}\E[(\ell_h-\ell^*)^2]
 \le\frac{(\ell_{\mathrm{frz}}-\ell^*)^2}{2\eta\nu H}+\frac{\eta V}{2\nu}.
 \label{eq:tracking_bound}
\end{equation}
If additionally $|J_f(e^\ell)-J_f(b^*)|\le A|\ell-\ell^*|$ on $I$ for a finite $A\ge0$, then
\begin{equation}
\begin{aligned}
 &\left|\frac1H\sum_{h=1}^{H}\E[\mathcal C_h(T_h(b_h))]-J_f(b^*)\right|\\
 &\qquad\le A\sqrt{\frac{(\ell_{\mathrm{frz}}-\ell^*)^2}{2\eta\nu H}+\frac{\eta V}{2\nu}}.
\end{aligned}
 \label{eq:cost_bound}
\end{equation}
\end{theorem}

\paragraph{Proof of Theorem~\ref{thm:tracking}.}
Let $e_h=\ell_h-\ell^*$, with initial error $e_1=\ell_{\mathrm{frz}}-\ell^*$. Lemma~\ref{lem:invariant} keeps $\ell_h$ in $I$. The upper cap is projection onto $(-\infty,\ell_{\max}]$, which contains $\ell^*$. Its nonexpansiveness gives
\begin{align*}
 \E[e_{h+1}^2\mid\hist_{h-1}]
 &\le e_h^2+2\eta e_h\bigl(1-g(\ell_h)/s^*\bigr)\\
 &\quad+\eta^2\E[(1-q_h/s^*)^2\mid\hist_{h-1}]\\
 &\le(1-2\eta\nu)e_h^2+\eta^2V.
\end{align*}
Taking expectations and summing over $h$ yields
\begin{align*}
 2\eta\nu\sum_{h=1}^{H}\E[e_h^2]
 &\le(\ell_{\mathrm{frz}}-\ell^*)^2-\E[e_{H+1}^2]+H\eta^2V\\
 &\le(\ell_{\mathrm{frz}}-\ell^*)^2+H\eta^2V,
\end{align*}
which proves~\eqref{eq:tracking_bound}. Iteration also gives
$\E[e_h^2]\le(1-2\eta\nu)^{h-1}(\ell_{\mathrm{frz}}-\ell^*)^2+\eta V/(2\nu)$.
Bounded feedback $0\le q_h\le b_{\max}$ gives
$V\le\max\{1,(b_{\max}/s^*-1)^2\}$.

For the cost conclusion, the conditional-mean identity and cost assumption imply
\begin{align*}
 &\left|\frac1H\sum_{h=1}^{H}\E[\mathcal C_h(T_h(b_h))]-J_f(b^*)\right|\\
 &\quad\le\frac A H\sum_{h=1}^{H}\E[|\ell_h-\ell^*|]\\
 &\quad\le A\sqrt{\frac1H\sum_{h=1}^{H}\E[(\ell_h-\ell^*)^2]}.
\end{align*}
Substituting~\eqref{eq:tracking_bound} proves~\eqref{eq:cost_bound}. \qed

\paragraph{Scope.}
For fixed $\eta$, the initial-error term decays as $1/H$, while the mean-squared bound retains a term proportional to $\eta$. The cost conclusion additionally requires the stated regularity of $J_f$. Sampling without replacement and deterministic budget rotations need not preserve the stationary conditional workload assumed here; their score regulation still follows Theorem~\ref{thm:score}. Finite empirical trajectory distributions give step functions in $G_f$ and $J_f$, and a jump in $J_f$ at $b^*$ precludes the finite-$A$ cost bound. The structural result of Theorem~\ref{thm:threshold} does not require these smoothness conditions.

\subsection{From score regulation to terminal disagreement}
\label{app:bridge}

Condition on the service history at predictor freezing, hold $f$ fixed, and consider subsequent requests drawn independently from a stationary workload. Use the post-freeze index $h=1,\ldots,H$, service history $\hist_{h-1}$ (with $\hist_0$ at freezing), and initial log threshold $\ell_{\mathrm{frz}}\in I$ from Appendix~\ref{app:tracking}. All expectations and probabilities below are conditional on $\hist_0$. The threshold $b_h$ is measurable with respect to $\hist_{h-1}$.

\paragraph{Calibration assumption.}
Define $R_f(b)=\E[D_h(T_h(b))]$. Assume that fixed constants $\beta\ge0$ and $\varepsilon_{\mathrm{cal}}\ge0$ satisfy
\begin{equation}
 R_f(b)\le\beta G_f(b)+\varepsilon_{\mathrm{cal}}
 \label{eq:calibration_bridge}
\end{equation}
for every threshold the controller can visit. This is an additional assumption relating delivered scores to endpoint disagreement.

\paragraph{Expected terminal-disagreement bound.}
Independence of the incoming request and predictability of $b_h$ give
\begin{align*}
 \E[D_h(T_h(b_h))\mid\hist_{h-1}]&=R_f(b_h),\\
 \E[q_h\mid\hist_{h-1}]&=G_f(b_h).
\end{align*}
Applying~\eqref{eq:calibration_bridge}, taking expectations, and using the pathwise score bound~\eqref{eq:general_score_bound} over the $H$-request window starting from $\ell_{\mathrm{frz}}$ yields
\begin{equation}
\begin{aligned}
 &\frac{1}{H}\sum_{h=1}^{H}\E[D_h(T_h(b_h))] \\
 &\quad\le \frac{\beta}{H}\sum_{h=1}^{H}\E[q_h] + \varepsilon_{\mathrm{cal}} \\
 &\quad\le \beta\!\left(s^* + \frac{s^*(\ell_{\mathrm{frz}} - \underline\ell)}{\eta H}\right)
     + \varepsilon_{\mathrm{cal}}.
\end{aligned}
 \label{eq:risk_bridge}
\end{equation}
Thus~\eqref{eq:calibration_bridge} is a sufficient condition for transferring score regulation to expected terminal disagreement. Assessing this condition requires endpoint comparisons at the delivery checkpoints selected by the policy. These comparisons can be reconstructed from completed evaluation trajectories; they remain unobserved after ordinary early exits.

\paragraph{High-probability mean-score bound.}
The differences $G_f(b_h)-q_h$ form a martingale difference sequence with conditional range width at most $b_{\max}$, since $0\le q_h\le b_h\le b_{\max}$. Combining the Azuma--Hoeffding inequality with~\eqref{eq:general_score_bound} gives, for $0<\alpha<1$, with probability at least $1-\alpha$,
\begin{equation}
\begin{aligned}
 \frac{1}{H}\sum_{h=1}^{H} G_f(b_h)
 &\le s^* + \frac{s^*(\ell_{\mathrm{frz}} - \underline\ell)}{\eta H} \\
 &\quad + b_{\max}\sqrt{\frac{\log(1/\alpha)}{2H}}.
\end{aligned}
 \label{eq:hp_score}
\end{equation}
This supplementary result bounds the average population score at the adaptively chosen thresholds. The expected-disagreement bound~\eqref{eq:risk_bridge} follows directly from the calibration assumption and the pathwise score bound.

% ===== Appendix C: experimental setup details and extended main results =====
\section{Experimental Setup and Extended Main Results}
\label{app:main_results}

This appendix complements Section~\ref{sec:experiments} with full reproducibility details (Appendix~\ref{app:exp_setup}), six-cell operating frontiers and paired statistical contrasts (Appendix~\ref{app:main_paired}), policy CPU and refitting timings (Appendix~\ref{app:main_cpu}), and concise extended baseline and deployment comparisons (Appendix~\ref{app:main_dev_deer}).

\subsection{Experimental Protocol and Implementation Details}
\label{app:exp_setup}

\paragraph{Models, Datasets, Licences, and Budgets.}
We evaluate \textbf{DeepSeek-R1-Distill-Llama-8B} (\texttt{deepseek-ai/DeepSeek-R1-Distill-\allowbreak Llama-8B}, 8B parameters, MIT licence;~\citealp{guo2025deepseekr1}) and \textbf{Qwen3.5-9B} (\texttt{Qwen/Qwen3.5-9B}, 9B parameters, Apache-2.0 licence;~\citealp{qwen2026qwen35}) in \texttt{bfloat16} across three English reasoning benchmarks. \textbf{MATH} (Hendrycks MATH, MIT;~\citealp{hendrycks2021math}) uses $400$ MATH-train development questions and a subject- and difficulty-stratified $500$-question held-out subset of the official Hendrycks MATH test split under reasoning budgets $\{4096, 8192, 16384\}$. \textbf{MMLU-Pro} (\texttt{TIGER-Lab/MMLU-Pro}, MIT;~\citealp{wang2024mmlupro}) uses $400$ development and $5{,}000$ category-stratified test questions (after normalised-text deduplication) under budgets $\{3072, 6144, 12288\}$. \textbf{GSM8K} (\texttt{openai/gsm8k}, MIT;~\citealp{cobbe2021gsm8k}) uses $400$ training-split development questions and all $1{,}319$ test questions under budgets $\{2048, 4096, 8192\}$. All models and datasets are used strictly within their intended academic research scope, and our implementation will be released under a permissive open-source licence. Within every model--benchmark cell, development and test sets are disjoint by question ID and normalised text; on MATH, an automated overlap audit additionally verifies $0/500$ overlap against all prior method-development, motivation, and development splits, and all evaluations use frozen, prespecified hyperparameters without reselection.

\paragraph{Trajectory Recording and Evaluation Protocol.}
Each question is recorded once in \texttt{bfloat16} (batch size $1$, native thinking enabled) with reasoning sampled at temperature $0.6$, $\mathrm{top\_p}=0.95$, $\mathrm{min\_p}=0.0$, and $\mathrm{top\_k}=20$ (Qwen3.5-9B) or $\mathrm{top\_k}=0$ (R1-Llama-8B) under a deterministic per-question \texttt{torch.Generator} seed. Following each model card, the task instruction (\emph{``Please reason step by step, and put your final answer within \textbackslash boxed\{\}.''} for MATH/GSM8K; \emph{``Please reason step by step, and put the letter of your final answer choice within \textbackslash boxed\{\} (for example, \textbackslash boxed\{A\}).''} for MMLU-Pro) is placed in the system message for Qwen3.5-9B and appended to the user prompt (no system prompt) for R1-Llama-8B. Every $256$ reasoning tokens (from token $0$) and at the endpoint (after natural \texttt{</think>}/EOS or at the budget cap), a branch deep-copies the full cache (KV tensors plus hybrid conv/recurrent states on Qwen3.5-9B), appends the forced answer inducer \texttt{\textbackslash n**Final Answer**\textbackslash n\textbackslash boxed\{} stepwise, decodes greedily (temperature $0.0$) up to a $256$-token guard until a balanced closing \texttt{\}} is emitted, and drops the branch copy so the live state and RNG remain untouched. Readouts that fail to close \texttt{\textbackslash boxed\{...\}} with non-empty content are marked invalid, excluded from eligible checkpoints $\eligible_i$, and reset persistence $r_{i,k}$; if a terminal reference is invalid, any valid early-exit answer counts as disagreeing. The motivation study (Fig.~\ref{fig:motivation}) inspects Qwen3.5-9B on $1{,}200$ MATH development questions under an $8{,}192$-token budget ($16$ nonterminal checkpoints $0, 512, \ldots, 7680$), and the stratified $500$-question MATH test split (question IDs and overlap audit script) will be provided in our code release. Primary six-cell evaluations use $\Delta=512$ across $20$ deterministic request orders ($0$--$19$), each paired with three deterministic budget rotations serving every test question once per rotation. Metrics average the three rotations within each order first, then report the mean and sample SD across the $20$ order means conditional on fixed recorded trajectories, with identical question sequences, budgets, and Full references shared by all methods.

\paragraph{\method{} Configuration and Baseline Tuning.}
Default \method{} follows Section~\ref{sec:method} with $s^*=0.02$, $L=3$ causal quantile knots, ridge weight $\lambda=1$, step size $\eta=0.05$, cap $b_{\max}=0.5$, freeze horizon $N_{\mathrm{learn}}=200$, startup criterion ($10$ label-bearing requests with at least $5$ examples per class), and refits every $10$ labelled requests, cold-started on each test stream without gold labels. Continual refitting (\method{}-cont.) shares the identical first-$200$ trajectory and continues refitting on the same cadence beyond request $200$.

All adaptive baselines in Table~\ref{tab:main_results} share the same periodic checkpoint grid, answer inducer, and recorded readouts. LASER is evaluated in single-request serial mode (unit concurrency in \citealp{tang2026laser}); DEER uses its paper's default threshold $\lambda=0.95$ unless another value is stated. CoDE-Stop and ES-CoT tune per-cell hyperparameters on the development stream by selecting the lowest-cost candidate within $1$\,pp of Full dev accuracy (or the highest-accuracy candidate if none qualifies). In MATH / MMLU-Pro / GSM8K order, this selects CoDE-Stop $\tau=7.0/7.0/3.5$ (R1) and $7.0/5.0/0.5$ (Qwen), and ES-CoT $d_{\min}=2/2/2$ (R1) and $3/2/2$ (Qwen).

\begin{figure*}[t]
\centering
\includegraphics[width=\textwidth]{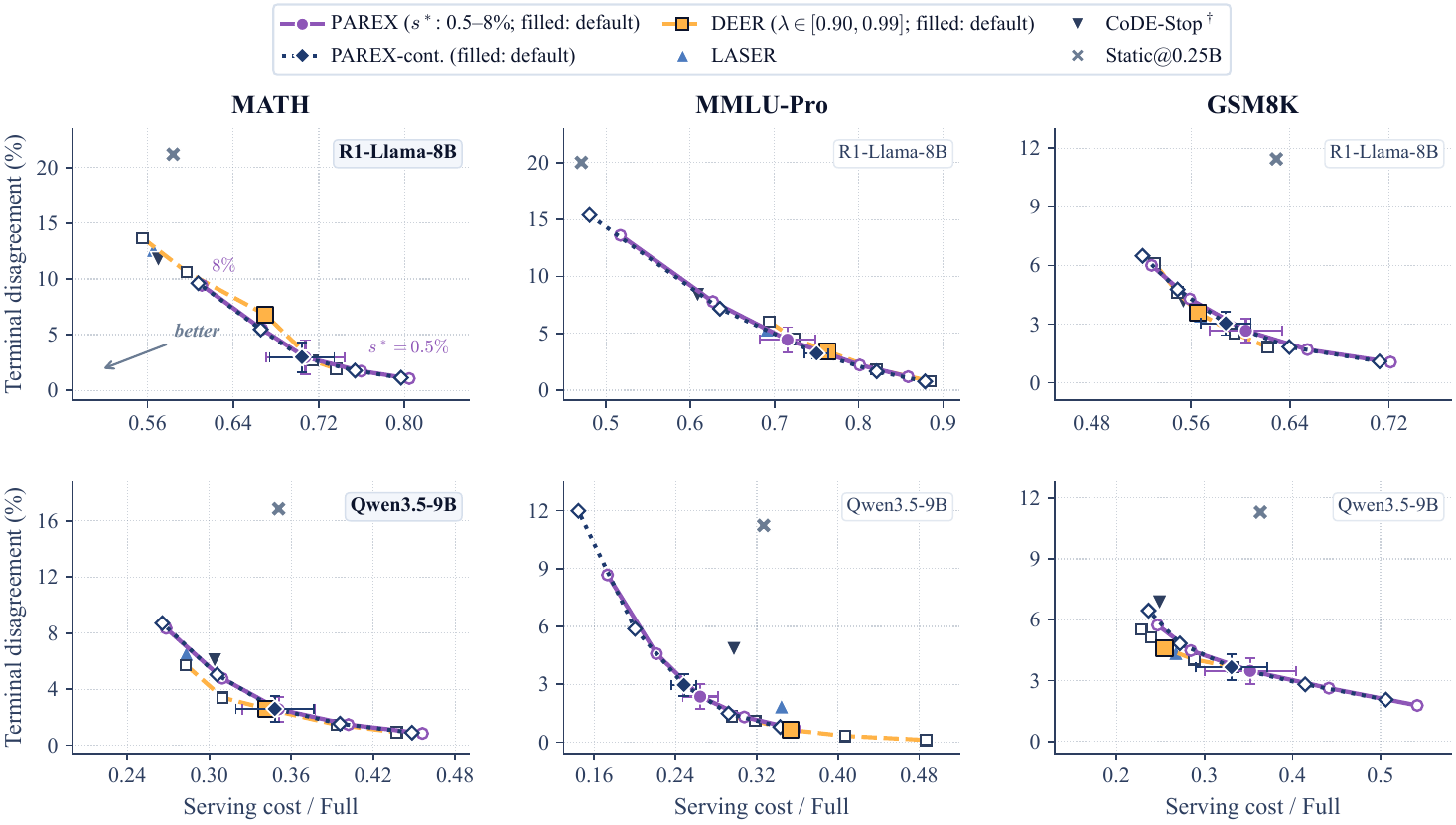}
\caption{\textbf{Twenty-order compute--preservation frontiers across all six workloads ($\Delta=512$).} Curves sweep $s^* \in \{0.5\%, 1\%, 2\%, 4\%, 8\%\}$ for \method{} and \method{}-cont.\ and $\lambda \in [0.90, 0.99]$ for DEER; filled markers denote defaults ($s^*=0.02$, DEER $\lambda=0.95$) with $\pm 1$ order SD bars. Lower-left is better; Full (Cost $1.00$, Dis.\ $0\%$) and conservative ES-CoT (Cost $0.91$--$1.01$) lie right of the zoomed range.}
\label{fig:main_tradeoff}
\end{figure*}

\paragraph{Cost Accounting and Statistical Inference.}
Primary serving cost is measured in serial single-request (batch size $1$) GPU wall-clock seconds via \texttt{time.perf\_counter()} bracketed by \texttt{torch.cuda.synchronize()} at prefill, reasoning-block, and branch boundaries. For request $i$ delivered at checkpoint $T_i$, total request time and its paired uninterrupted baseline are
\begin{equation}
\begin{aligned}
 \mathcal C_i(T_i) &= t_i^{\mathrm{prefill}} + t_i^{\mathrm{reason}}(T_i) \\
  &\quad + \sum_{m=0}^{T_i} t_{i,m}^{\mathrm{read}} + n_i^{\mathrm{chk}} c_{\mathrm{chk}}, \\
 \mathcal C_i^{\mathrm{Full}} &= t_i^{\mathrm{prefill}} + t_i^{\mathrm{reason}}(K_i) + t_{i,K_i}^{\mathrm{read}},
\end{aligned}
 \label{eq:cost_seconds}
\end{equation}
where $t_i^{\mathrm{reason}}(k)$ sums synchronised main-trace reasoning blocks through checkpoint $k$ (excluding branches), $t_{i,m}^{\mathrm{read}}$ covers full cache deep-copy snapshotting, forced inducer append, greedy boxed decoding, and copy release (leaving the untouched main cache with no separate restore step), and $n_i^{\mathrm{chk}}$ counts executed answer-equivalence comparisons at $c_{\mathrm{chk}} = 6.96\times 10^{-4}$\,s per call. For each order and budget rotation over $M$ requests, reported Serving Cost is the total-stream time ratio rather than the mean of per-request ratios:
\begin{equation}
 \mathrm{Cost} = \frac{\sum_{i=1}^{M} \mathcal C_i(T_i)}{\sum_{i=1}^{M} \mathcal C_i^{\mathrm{Full}}},
 \label{eq:stream_cost_ratio}
\end{equation}
with each request's $\mathcal C_i(T_i)$ and $\mathcal C_i^{\mathrm{Full}}$ taken from the same GPU recording; rotation values are averaged within each order and then across all $20$ orders (the overall $50\%$ compute reduction in Section~\ref{sec:main_results} is $1 - 0.499$ across the six workload means). Policy CPU runtime is measured separately in Appendix~\ref{app:main_cpu} on an AMD Ryzen Threadripper PRO 5965WX ($1$ BLAS thread). Paired $95\%$ bootstrap CIs in Table~\ref{tab:app_paired_deer95} resample questions across all $20$ orders and $3$ rotations ($1{,}000$ draws, seed $0$) conditional on saved policies and trajectories.

\paragraph{Computing Infrastructure and Software Stack.}
Trajectories are recorded across NVIDIA RTX 4090 (24\,GB) and RTX A6000 (48\,GB) GPUs using PyTorch~\citep{paszke2019pytorch} and Hugging Face Transformers~\citep{wolf2020transformers}, with each question paired against its same-GPU uninterrupted Full reference and stream ratios aggregated in raw recorded seconds; all policy replays and ablations run offline on CPU. Answer extraction and equivalence checking use \texttt{math-verify==0.9.0} (backed by \texttt{latex2sympy2\_extended==1.11.0} and \texttt{antlr4-python3-runtime==4.13.2}, with symmetric verification and exact-string fallback) for \texttt{\textbackslash boxed\{\}} expressions on MATH, exact rational equality via Python's \texttt{fractions.Fraction} on GSM8K, and Unicode NFKC / LaTeX-normalised case-insensitive option matching (\texttt{A}--\texttt{J}) on MMLU-Pro. Online \method{} feature construction, Newton--Raphson ridge-logistic fitting, and log-threshold control are implemented in Python with NumPy, while SciPy and Pandas support offline analysis.

\subsection{Six-Cell Operating Frontiers and Statistical Contrasts}
\label{app:main_paired}

Figure~\ref{fig:main_tradeoff} presents complete compute--preservation frontiers across all six workloads, sweeping five \method{} score targets ($s^* \in \{0.5\%, 1\%, 2\%, 4\%, 8\%\}$) and five DEER confidence thresholds ($\lambda \in \{0.90, 0.925, 0.95, 0.975, 0.99\}$). Across all six workloads for both \method{} and \method{}-cont., increasing $s^*$ strictly lowers mean serving cost, monotonically increases actual disagreement $D$, and strictly raises mean delivered score $\bar q$. Whereas DEER's $[0.90, 0.99]$ sweep cannot lower disagreement below $3.66\%$ on Qwen GSM8K nor lower serving cost below $0.295$ on Qwen MMLU-Pro, \method{}'s single score dial smoothly spans both regimes. Although neither method dominates every isolated operating point (for instance, DEER remains strong in the ultra-low-disagreement regime of Qwen MMLU-Pro), \method{} delivers more consistent protection across models and task difficulties without per-task retuning.

Table~\ref{tab:app_paired_deer95} supplements Table~\ref{tab:main_results} with $20$-order mean early-exit rates, between-order sample SDs, and question-cluster $95\%$ paired bootstrap contrasts against DEER. On R1 MATH and GSM8K, default \method{} delivers statistically significant accuracy gains and disagreement reductions over DEER, and \method{}-cont.\ likewise achieves statistically significant disagreement reductions on both benchmarks. On noisier R1 MMLU-Pro streams, \method{}-cont.\ more than halves between-order variance relative to default \method{} (Cost SD $0.014$ vs.\ $0.033$; Dis.\ SD $0.41$ vs.\ $1.11$\,pp; Acc.\ SD $0.15$ vs.\ $0.41$\,pp) and improves mean cost, disagreement, and accuracy over DEER.

\begin{table*}[t]
\centering\fontsize{8pt}{9.6pt}\selectfont
\setlength{\tabcolsep}{2.2pt}
\begin{tabular}{@{}ll r rrr rrr@{}}
\toprule
 & & & \multicolumn{3}{c}{\textbf{20-Order SD}} & \multicolumn{3}{c}{\textbf{vs.\ DEER [95\% CI]}} \\
\cmidrule(lr){4-6}\cmidrule(lr){7-9}
Workload & Lifecycle & Exit & Cost & Dis. & Acc. & $\Delta$Cost (pp) & $\Delta$Dis.\ (pp) & $\Delta$Acc.\ (pp) \\
\midrule
R1 $\times$ MATH       & \method{}       & 65.4 & 0.036 & 1.55 & 0.80 & $+3.74$ $[+1.93,+5.68]$  & $-3.84$ $[-5.49,-2.38]$ & $+1.39$ $[+0.02,+2.94]$ \\
R1 $\times$ MATH       & \method{}-cont. & 65.8 & 0.030 & 1.34 & 0.68 & $+3.43$ $[+1.71,+5.14]$  & $-3.82$ $[-5.45,-2.34]$ & $+1.35$ $[-0.01,+2.85]$ \\
R1 $\times$ MMLU-Pro   & \method{}       & 65.5 & 0.033 & 1.11 & 0.41 & $-4.77$ $[-5.20,-4.35]$  & $+1.02$ $[+0.78,+1.26]$ & $+0.05$ $[-0.14,+0.25]$ \\
R1 $\times$ MMLU-Pro   & \method{}-cont. & 62.0 & 0.014 & 0.41 & 0.15 & $-1.30$ $[-1.66,-0.91]$  & $-0.19$ $[-0.45,+0.05]$ & $+0.31$ $[+0.12,+0.52]$ \\
R1 $\times$ GSM8K      & \method{}       & 82.6 & 0.029 & 0.60 & 0.35 & $+3.88$ $[+3.20,+4.59]$  & $-0.93$ $[-1.44,-0.46]$ & $+0.81$ $[+0.38,+1.28]$ \\
R1 $\times$ GSM8K      & \method{}-cont. & 84.0 & 0.020 & 0.60 & 0.34 & $+2.24$ $[+1.64,+2.84]$  & $-0.54$ $[-0.99,-0.15]$ & $+0.56$ $[+0.20,+0.95]$ \\
\midrule
Qwen $\times$ MATH     & \method{}       & 86.7 & 0.027 & 0.87 & 0.62 & $+0.89$ $[+0.43,+1.32]$  & $-0.03$ $[-0.55,+0.50]$ & $+0.09$ $[-0.46,+0.54]$ \\
Qwen $\times$ MATH     & \method{}-cont. & 86.8 & 0.029 & 0.91 & 0.66 & $+0.60$ $[+0.32,+0.91]$  & $+0.00$ $[-0.39,+0.60]$ & $+0.09$ $[-0.54,+0.42]$ \\
Qwen $\times$ MMLU-Pro & \method{}       & 92.6 & 0.017 & 0.65 & 0.25 & $-8.88$ $[-9.33,-8.46]$  & $+1.73$ $[+1.49,+2.01]$ & $-0.62$ $[-0.88,-0.39]$ \\
Qwen $\times$ MMLU-Pro & \method{}-cont. & 93.3 & 0.012 & 0.57 & 0.23 & $-10.49$ $[-10.99,-10.01]$ & $+2.33$ $[+2.03,+2.67]$ & $-0.88$ $[-1.19,-0.58]$ \\
Qwen $\times$ GSM8K    & \method{}       & 84.4 & 0.052 & 0.64 & 0.22 & $+9.73$ $[+9.13,+10.37]$ & $-1.12$ $[-1.60,-0.67]$ & $-0.11$ $[-0.52,+0.30]$ \\
Qwen $\times$ GSM8K    & \method{}-cont. & 87.0 & 0.041 & 0.63 & 0.15 & $+7.60$ $[+7.03,+8.19]$  & $-0.94$ $[-1.39,-0.52]$ & $-0.05$ $[-0.42,+0.33]$ \\
\bottomrule
\end{tabular}
\caption{\textbf{Twenty-order exit rates, SDs, and paired bootstrap contrasts against shared-grid DEER ($\Delta=512$, $s^*=0.02$).} Baseline $20$-order exit rates (\%) on R1 (MATH/MMLU/GSM) and Qwen (MATH/MMLU/GSM): Static $51.7/58.6/54.6$ and $82.9/91.2/77.6$; ES-CoT $9.4/6.4/1.1$ and $15.3/4.1/1.4$; CoDE-Stop $78.7/69.7/87.0$ and $89.3/92.6/97.1$; LASER $79.9/62.7/85.6$ and $93.3/88.0/96.3$; DEER $74.3/61.2/86.1$ and $86.7/85.9/96.7$. CIs use $1{,}000$ question-cluster draws (seed $0$, conditional on saved policies).}
\label{tab:app_paired_deer95}
\end{table*}

\subsection{Policy Runtime and Predictor-Fitting Overhead}
\label{app:main_cpu}

Table~\ref{tab:app_cpu_v03} measures total CPU runtime for feature extraction, scoring, label construction, predictor refitting, and threshold updates across all six workloads. Default \method{} averages $0.130$--$0.304$\,ms per request ($16.1$--$19.8$ refits; fit CPU $\le 0.025$\,ms/req), and even \method{}-cont.\ ($45.7$--$485.4$ refits) requires only $0.225$--$0.663$\,ms per request (fit CPU $\le 0.406$\,ms/req). Adding policy wall-clock time to GPU service work changes Cost/Full by at most $0.00048$\,pp for \method{} and $0.00111$\,pp for \method{}-cont., confirming negligible policy CPU overhead.

\begin{table}[t]
\centering\scriptsize
\setlength{\tabcolsep}{3.0pt}
\begin{tabular}{@{}l rrr@{}}
\toprule
Workload & Refits & Wall (ms/req) & $\Delta$Cost (pp) \\
\midrule
R1 $\times$ MATH       & 19.1 / 48.4  & 0.290 / 0.357 & 0.00039 / 0.00048 \\
R1 $\times$ MMLU-Pro   & 18.9 / 485.4 & 0.228 / 0.663 & 0.00038 / 0.00111 \\
R1 $\times$ GSM8K      & 19.8 / 131.0 & 0.130 / 0.225 & 0.00048 / 0.00084 \\
\midrule
Qwen $\times$ MATH     & 18.4 / 45.7  & 0.304 / 0.367 & 0.00016 / 0.00019 \\
Qwen $\times$ MMLU-Pro & 16.1 / 357.0 & 0.173 / 0.396 & 0.00015 / 0.00034 \\
Qwen $\times$ GSM8K    & 19.7 / 127.4 & 0.144 / 0.239 & 0.00021 / 0.00035 \\
\bottomrule
\end{tabular}
\caption{\textbf{Policy CPU and refitting overhead ($20$-order mean, $\Delta=512$, $s^*=0.02$).} Entries show \method{} / \method{}-cont.; DEER takes $0.002$--$0.005$\,ms/req ($0$ refits). $\Delta$Cost adds policy wall time to GPU work, normalised by Full.}
\label{tab:app_cpu_v03}
\end{table}

\subsection{Extended Baseline and Deployment Comparisons}
\label{app:main_dev_deer}
\label{app:main_atp}

\paragraph{Development-Tuned DEER and Monitoring Overhead.}
Applying the per-cell development-selection rule to shared-grid DEER spreads its chosen threshold across the entire sweep ($0.99$ on R1 MATH and GSM8K, $0.95$ on R1 MMLU-Pro, $0.975$ on Qwen MATH, and $0.90$ on Qwen MMLU-Pro and GSM8K). Even with labelled per-cell tuning, dev-tuned DEER's disagreement still varies $4.2\times$ across workloads ($1.33\%$ to $5.53\%$), underscoring why raw confidence cutoffs lack portable risk semantics without gold tuning. Monitoring overhead itself remains minor: instrumented Full (executing all intermediate readouts with zero exits) adds only $1.9\%$--$2.6\%$ work over plain Full, while static caps at $0.5B$ and $0.75B$ incur up to $11.5\%$ and $6.7\%$ disagreement.

\paragraph{Warm-Start Transfer.}
Transferring a predictor and controller state trained on the $400$-request development stream modestly trims test-only serving cost once amortised over long streams (quantified across five serving orders on MMLU-Pro in Table~\ref{tab:app_grid}, Appendix~\ref{app:mech_sens}). Because cold-start \method{} adapts rapidly without requiring a separate development stream, we adopt cold start by default.

\paragraph{Native Transition-Triggered DEER.}
We also evaluated paired native \texttt{Wait}-transition DEER adaptations on Qwen3.5-9B GSM8K after repairing a final-answer length truncation cap. Under native triggers, code-default and greedy ATP-DEER exit conservatively ($16.4\%$--$23.4\%$), yielding $0.00\%$--$0.20\%$ disagreement at $0.935$--$0.970$ approximate cross-GPU cost relative to Full, while reconstructed DEER-Pro does not exit. The shared-grid comparison in Table~\ref{tab:main_results} thus provides both stronger baseline speedups and a strictly controlled, same-hardware evaluation.

% ===== Appendix D: extended mechanism ablations and sensitivity analyses =====
\section{Extended Mechanism Ablations and Sensitivity Analyses}
\label{app:mechanism_details}

This appendix provides the controlled MMLU-Pro ablation protocol (Appendix~\ref{app:mech_protocol}), complete five-target control tables (Appendix~\ref{app:mech_control}), matched-exposure and closed-loop proxy-feedback analyses and trajectory-feature ablations (Appendix~\ref{app:mech_feedback}), and step-size ($\eta$) and checkpoint-grid ($\Delta$) sensitivities (Appendix~\ref{app:mech_sens}).

\subsection{Controlled Ablation Protocol}
\label{app:mech_protocol}

All controlled ablations evaluate DeepSeek-R1-Distill-Llama-8B and Qwen3.5-9B on MMLU-Pro ($400$ development and $5{,}000$ evaluation questions, shared across both models with disjoint IDs and normalised text, budgets $\{3072, 6144, 12288\}$, primary $\Delta=512$). We run five deterministic serving orders ($0$--$4$), each paired with three budget rotations; metrics average rotations within each order first, then report the mean and sample SD across the five orders. Prefix AUC and Brier weight eligible nonterminal prefixes, whereas serving metrics weight requests. Retrospective Cost@$D \le x\%$ and the fixed-threshold score oracle optimise over exact decision breakpoints in $[0, 0.5]$ under identical monitoring costs and serve as evaluation diagnostics rather than deployable rules.

\begin{table*}[t]
\centering\small
\setlength{\tabcolsep}{4.5pt}
\begin{tabular}{lr rrrr rrr}
\toprule
Model & $s^*$ (\%) & Active cost & Fixed $b{=}s^*$ & Oracle cost & Gap (pp) & Active $\bar q$ (\%) & Active $D$ (\%) & Active Acc.\ (\%) \\
\midrule
R1 & 0.5 & $0.787_{\pm.075}$ & 0.877 & 0.786 & 0.18 & 0.497 & $2.85_{\pm1.83}$ & 57.43 \\
R1 & 1.0 & $0.746_{\pm.072}$ & 0.846 & 0.743 & 0.22 & 0.994 & $3.92_{\pm2.22}$ & 57.13 \\
R1 & 2.0 & $0.694_{\pm.066}$ & 0.807 & 0.692 & 0.21 & 1.988 & $5.57_{\pm2.62}$ & 56.65 \\
R1 & 4.0 & $0.634_{\pm.062}$ & 0.761 & 0.631 & 0.24 & 3.979 & $8.00_{\pm3.03}$ & 55.98 \\
R1 & 8.0 & $0.557_{\pm.055}$ & 0.703 & 0.555 & 0.18 & 7.956 & $12.08_{\pm3.15}$ & 54.83 \\
\midrule
Qwen & 0.5 & $0.336_{\pm.022}$ & 0.406 & 0.335 & 0.11 & 0.497 & $0.88_{\pm.19}$ & 81.07 \\
Qwen & 1.0 & $0.296_{\pm.014}$ & 0.364 & 0.294 & 0.13 & 0.995 & $1.41_{\pm.20}$ & 80.90 \\
Qwen & 2.0 & $0.257_{\pm.010}$ & 0.328 & 0.256 & 0.09 & 1.988 & $2.48_{\pm.35}$ & 80.53 \\
Qwen & 4.0 & $0.219_{\pm.009}$ & 0.294 & 0.217 & 0.13 & 3.976 & $4.47_{\pm.39}$ & 79.68 \\
Qwen & 8.0 & $0.177_{\pm.007}$ & 0.261 & 0.175 & 0.18 & 7.911 & $7.93_{\pm.62}$ & 77.90 \\
\bottomrule
\end{tabular}
\caption{\textbf{Five-target frozen-predictor control scan on MMLU-Pro ($\Delta=512$).} All controllers share one frozen $(\theta, \kappa, \mu, \gamma)$ tuple per stream; Gap is Active minus Oracle cost (pp of Full); subscripts denote five-order SD. At $s^*=2\%$, Fixed $b=s^*$ yields $\bar q=0.326\%$ ($D=2.36\%$) on R1 and $\bar q=0.536\%$ ($D=0.93\%$) on Qwen.}
\label{tab:app_control_scan}
\end{table*}

\subsection{Complete Frozen-Predictor Control Scan}
\label{app:mech_control}

Table~\ref{tab:app_control_scan} reports the full five-target frozen-predictor scan corresponding to Figure~\ref{fig:mechanisms}(a)--(b), where all three controllers share the identical frozen $(\theta, \kappa, \mu, \gamma)$ tuple per stream. Across all five targets and both models, active online control cuts serving cost relative to fixed $b=s^*$ by $10.3\%$--$20.8\%$ on R1-Llama-8B and $17.3\%$--$32.3\%$ on Qwen3.5-9B while tracking the retrospective fixed-threshold oracle within $0.09$--$0.24$\,pp of Full work. Zero upper-cap hits occur for $s^* \le 0.02$; mild clipping at $b_{\max}=0.5$ accounts for Qwen's $\bar q = 7.911\%$ at $s^*=8\%$ via the clipping term in~\eqref{eq:identity}.

\subsection{Proxy-Feedback Learning and Trajectory Features}
\label{app:mech_feedback}
\label{app:mech_features}

\begin{figure*}[t]
\centering
\includegraphics[width=\textwidth]{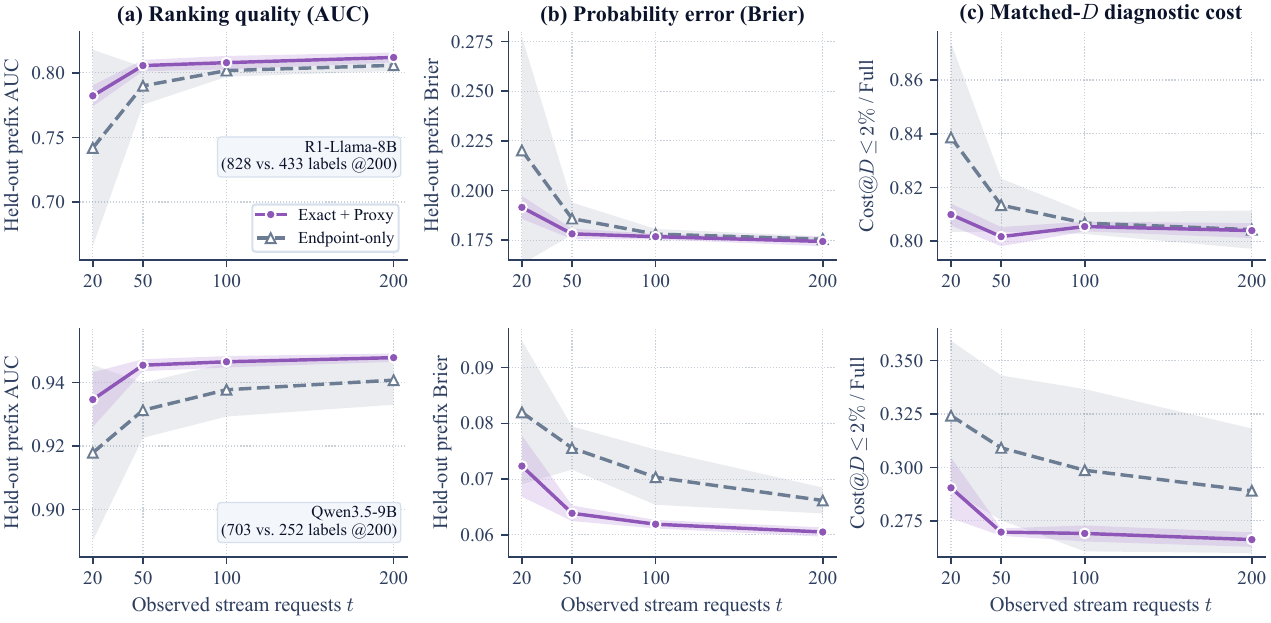}
\caption{\textbf{Three-metric proxy-feedback learning trajectories under matched visible exposure.} Exact+Proxy vs.\ Endpoint-only shadows on $5{,}000$ disjoint MMLU-Pro test questions at $t \in \{20, 50, 100, 200\}$ ($\Delta=512$; shaded bands show $\pm 1$ five-order SD).}
\label{fig:app_feedback}
\end{figure*}

Figure~\ref{fig:app_feedback} and Table~\ref{tab:app_feedback} extend Figure~\ref{fig:mechanisms}(c) across prefix AUC, Brier error, Cost@$D{\le}2\%$, and accumulated label counts under matched visible trajectories. Reusing early-exit proxy comparisons roughly doubles to triples the training labels by request $200$ ($828.5$ vs.\ $432.9$ on R1; $703.1$ vs.\ $251.9$ on Qwen), improves AUC and Brier in all $5/5$ orders on both models at $t=50$, and satisfies Proposition~\ref{prop:proxy} with zero violations. Consistent with the theoretical discrepancy bound, proxy-label corruption tracks exit disagreement closely ($1.18\%$ on well-calibrated Qwen vs.\ $6.54\%$ on noisier R1), explaining why proxy supervision retains strong matched-disagreement cost gains at $t=200$ on Qwen while concentrating gains in early adaptation on R1.

\begin{table*}[t]
\centering\footnotesize
\setlength{\tabcolsep}{4.2pt}
\begin{tabular}{@{}ll rrrr rrrr@{}}
\toprule
 & & \multicolumn{4}{c}{\textbf{R1-Llama-8B}} & \multicolumn{4}{c}{\textbf{Qwen3.5-9B}} \\
\cmidrule(lr){3-6}\cmidrule(lr){7-10}
$t$ & Shadow labels & AUC & Brier & Cost@2\% & Labels & AUC & Brier & Cost@2\% & Labels \\
\midrule
20  & Exact + Proxy & $0.7823_{\pm.0081}$ & 0.1915 & $0.810_{\pm.004}$ & 100.5 & $0.9346_{\pm.0086}$ & 0.0723 & $0.290_{\pm.014}$ & 185.7 \\
20  & Endpoint-only & $0.7418_{\pm.0760}$ & 0.2202 & $0.839_{\pm.035}$ & 87.3  & $0.9179_{\pm.0277}$ & 0.0820 & $0.324_{\pm.035}$ & 145.1 \\
\midrule
50  & Exact + Proxy & $0.8057_{\pm.0044}$ & 0.1782 & $0.802_{\pm.004}$ & 227.3 & $0.9455_{\pm.0019}$ & 0.0639 & $0.270_{\pm.002}$ & 300.1 \\
50  & Endpoint-only & $0.7900_{\pm.0146}$ & 0.1859 & $0.813_{\pm.010}$ & 151.3 & $0.9313_{\pm.0087}$ & 0.0756 & $0.309_{\pm.034}$ & 178.1 \\
\midrule
200 & Exact + Proxy & $0.8120_{\pm.0038}$ & 0.1744 & $0.804_{\pm.003}$ & 828.5 & $0.9478_{\pm.0013}$ & 0.0605 & $0.266_{\pm.003}$ & 703.1 \\
200 & Endpoint-only & $0.8059_{\pm.0044}$ & 0.1755 & $0.804_{\pm.007}$ & 432.9 & $0.9408_{\pm.0077}$ & 0.0662 & $0.289_{\pm.029}$ & 251.9 \\
\bottomrule
\end{tabular}
\caption{\textbf{Matched-exposure shadow learning over observed requests $t \in \{20, 50, 200\}$ ($\Delta=512$).} Both learners train on identical visible prefixes from the default rollout; subscripts show five-order SD.}
\label{tab:app_feedback}
\end{table*}

\paragraph{Closed-Loop Five-Target Sweep and Extended Exact-Only Cold Starts.}
To verify proxy supervision when each learner governs its own stopping decisions and induced data stream, Table~\ref{tab:app_closed_proxy} runs independent cold-start closed-loop replays across all five score targets ($s^* \in \{0.5\%, 1\%, 2\%, 4\%, 8\%\}$, five orders, three rotations; $750$ runs total across five arms, zero violations of Theorem~\ref{thm:score}). Alongside \emph{Exact+Proxy} and \emph{Endpoint-only} (both first fitting at $t=10$ and refitting up to $200$), we evaluate extended exact-only cold-start baselines (\emph{Cold-50}, \emph{Cold-100}, \emph{Cold-200}) that keep early exit disabled for $N_{\mathrm{cold}} \in \{50, 100, 200\}$ label-bearing completed requests, fit once exclusively on exact labels ($548.5 / 1{,}088.9 / 2{,}174.1$ labels on Qwen and $293.2 / 601.9 / 1{,}225.7$ on R1; zero proxy labels), freeze immediately, and deploy the identical active threshold controller with all paid cold-start work included in serving cost. Because \emph{Endpoint-only} discards early exits, raising $s^*$ starves it of updates before freezing: refits drop from $11.3$ to $5.1$ on R1 and from $6.0$ to $2.1$ on Qwen (versus $19.2$--$17.7$ and $18.3$--$13.7$ for \emph{Exact+Proxy}), and on Qwen its realised disagreement stays compressed well below the target ($0.21\%$--$3.08\%$ vs.\ $0.69\%$--$8.19\%$). Comparing arms at a single $s^*$ therefore reflects different operating points rather than a matched-fidelity contrast. Interpolating each order's five-point closed-loop curve along adjacent monotone segments without extrapolation (Table~\ref{tab:app_closed_proxy}, bottom) yields direct two-way matched comparisons:
\begin{itemize}
  \item \textbf{Vs.\ Endpoint-only (full stream, $N=5{,}000$).} On Qwen (low proxy noise, $1.18\%$), \emph{Exact+Proxy} cuts closed-loop serving cost by $2.20$\,pp at $D=1\%$ ($4/5$ orders) and $2.99$\,pp at $D=2\%$ ($5/5$ orders) while shrinking between-order cost SD nearly an order of magnitude ($0.002$--$0.003$ vs.\ $0.021$--$0.024$). On R1 (higher proxy noise, $6.54\%$), matched-disagreement mean cost reductions are modest ($0.20$--$0.81$\,pp across $D \in \{3\%, 4\%, 5\%\}$, $3/5$--$4/5$ orders), accompanied by consistently lower between-order cost SD ($0.004$--$0.005$ vs.\ $0.007$--$0.009$).
  \item \textbf{Vs.\ Extended Exact-Only Cold Starts ($N_{\mathrm{cold}} \in \{50, 100, 200\}$).} Even when amortised over the full $5{,}000$-request stream, \emph{Exact+Proxy} outperforms all three extended cold-start baselines at every fully paired matched-disagreement and matched-cost point on both models: it saves $1.2$--$2.9$\,pp serving cost on Qwen ($D \in \{1\%, 2\%, 3\%\}$) and $1.0$--$2.6$\,pp on R1 ($D \in \{3\%, 4\%, 5\%\}$), and reduces realised disagreement at matched serving cost by $0.35$--$0.72$\,pp at $\text{Cost}=0.30$ ($1.58$\,pp vs.\ \emph{Cold-200} at $\text{Cost}=0.25$) on Qwen and $0.34$--$0.57$\,pp at $\text{Cost}=0.75$ on R1. Shorter cold starts (\emph{Cold-50}/\emph{100}) suffer weaker or higher-variance predictors while still paying upfront full-run compute, whereas \emph{Cold-200} cannot recover its $200$-request cold-start compute tax even after $5{,}000$ requests. On shorter streams matching typical deployment or benchmark lengths, the upfront cold-start penalty amplifies sharply: at $N=1{,}000$, \emph{Exact+Proxy} saves $3.2$--$13.1$\,pp on Qwen ($D=2\%$) and $1.8$--$4.0$\,pp on R1 ($D=3\%$); at $N=500$, savings widen to $5.6$--$26.6$\,pp on Qwen and $1.8$--$7.5$\,pp on R1.
\end{itemize}

\begin{table*}[t]
\centering\fontsize{8pt}{9.6pt}\selectfont
\renewcommand{\arraystretch}{1.0}
\setlength{\tabcolsep}{2.8pt}
\begin{tabular}{@{}lr rrrrr rrrrr@{}}
\toprule
 & & \multicolumn{5}{c}{\textbf{Exact + Proxy} (closed loop)} & \multicolumn{5}{c}{\textbf{Endpoint-only} (closed loop)} \\
\cmidrule(lr){3-7}\cmidrule(lr){8-12}
Model & $s^*$ (\%) & Cost & Dis.\ (\%) & Acc.\ (\%) & Fits & Labels & Cost & Dis.\ (\%) & Acc.\ (\%) & Fits & Labels \\
\midrule
R1 & 0.5 & $0.841_{\pm.047}$ & $1.45_{\pm.75}$  & 57.82 & 19.2 & 986.4 & $0.851_{\pm.043}$ & $1.30_{\pm.60}$  & 57.87 & 11.3 & 702.1 \\
R1 & 1.0 & $0.785_{\pm.054}$ & $2.55_{\pm1.18}$ & 57.46 & 19.0 & 920.5 & $0.810_{\pm.038}$ & $1.97_{\pm.72}$  & 57.65 & 10.1 & 604.4 \\
R1 & 2.0 & $0.695_{\pm.036}$ & $5.05_{\pm1.38}$ & 56.78 & 18.7 & 837.8 & $0.759_{\pm.046}$ & $3.26_{\pm1.20}$ & 57.29 &  8.7 & 508.5 \\
R1 & 4.0 & $0.595_{\pm.027}$ & $9.21_{\pm1.54}$ & 55.73 & 18.2 & 744.3 & $0.665_{\pm.033}$ & $6.52_{\pm1.27}$ & 56.47 &  7.1 & 398.1 \\
R1 & 8.0 & $0.470_{\pm.033}$ & $16.21_{\pm1.74}$ & 53.62 & 17.7 & 633.5 & $0.539_{\pm.032}$ & $12.23_{\pm2.41}$ & 55.01 &  5.1 & 267.3 \\
\midrule
Qwen & 0.5 & $0.354_{\pm.023}$ & $0.69_{\pm.19}$ & 81.13 & 18.3 & 1{,}046.3 & $0.480_{\pm.036}$ & $0.21_{\pm.09}$ & 81.37 & 6.0 & 614.3 \\
Qwen & 1.0 & $0.307_{\pm.012}$ & $1.20_{\pm.16}$ & 80.97 & 16.7 & 897.3 & $0.414_{\pm.029}$ & $0.36_{\pm.13}$ & 81.30 & 4.8 & 504.5 \\
Qwen & 2.0 & $0.267_{\pm.014}$ & $2.16_{\pm.42}$ & 80.65 & 15.9 & 769.7 & $0.362_{\pm.029}$ & $0.81_{\pm.28}$ & 81.17 & 3.9 & 394.5 \\
Qwen & 4.0 & $0.224_{\pm.015}$ & $4.28_{\pm.79}$ & 79.74 & 14.8 & 646.9 & $0.316_{\pm.027}$ & $1.45_{\pm.43}$ & 80.93 & 2.9 & 323.6 \\
Qwen & 8.0 & $0.177_{\pm.006}$ & $8.19_{\pm.75}$ & 77.71 & 13.7 & 540.7 & $0.278_{\pm.043}$ & $3.08_{\pm.89}$ & 80.35 & 2.1 & 242.8 \\
\bottomrule
\end{tabular}

\vspace{4pt}
\setlength{\tabcolsep}{3.6pt}
\begin{tabular}{@{}ll r rrrr@{}}
\toprule
Model & Matched Point & Exact + Proxy & Endpoint-only ($\Delta$) & Cold-50 ($\Delta$) & Cold-100 ($\Delta$) & Cold-200 ($\Delta$) \\
\midrule
\multicolumn{7}{@{}l}{\textit{Full stream ($N=5{,}000$): Serving Cost at matched realised disagreement $D$ ($\Delta$ in pp, negative favours Exact+Proxy)}} \\
R1   & $D=3\%$ & $\mathbf{0.766}_{\pm.005}$ & $0.768$ ($-0.2$) & $0.780$ ($-1.4$) & $0.782$ ($-1.6$) & $0.775$ ($-1.0$) \\
R1   & $D=4\%$ & $\mathbf{0.727}_{\pm.005}$ & $0.734$ ($-0.7$) & $0.749$ ($-2.2$) & $0.749$ ($-2.2$) & $0.741$ ($-1.4$) \\
R1   & $D=5\%$ & $\mathbf{0.696}_{\pm.004}$ & $0.704$ ($-0.8$) & $0.723$ ($-2.6$) & $0.720$ ($-2.4$) & --- \\
Qwen & $D=1\%$ & $\mathbf{0.324}_{\pm.003}$ & $0.346$ ($-2.2$) & $0.338$ ($-1.4$) & $0.336$ ($-1.2$) & $0.347$ ($-2.3$) \\
Qwen & $D=2\%$ & $\mathbf{0.274}_{\pm.002}$ & $0.304$ ($-3.0$) & $0.290$ ($-1.7$) & $0.290$ ($-1.6$) & $0.301$ ($-2.8$) \\
Qwen & $D=3\%$ & $\mathbf{0.248}_{\pm.002}$ & --- & --- & $0.263$ ($-1.5$) & $0.277$ ($-2.9$) \\
\midrule
\multicolumn{7}{@{}l}{\textit{Full stream ($N=5{,}000$): Realised disagreement $D$ (\%) at matched serving cost ($\Delta$ in pp, negative favours Exact+Proxy)}} \\
R1   & $\text{Cost}=0.75$ & $\mathbf{3.38}_{\pm.13}$ & $3.51$ ($-0.13$) & $3.95$ ($-0.57$) & $3.92$ ($-0.54$) & $3.72$ ($-0.34$) \\
Qwen & $\text{Cost}=0.30$ & $\mathbf{1.34}_{\pm.05}$ & --- & $1.68$ ($-0.35$) & $1.78$ ($-0.44$) & $2.06$ ($-0.72$) \\
Qwen & $\text{Cost}=0.25$ & $\mathbf{2.88}_{\pm.10}$ & --- & --- & --- & $4.46$ ($-1.58$) \\
\midrule
\multicolumn{7}{@{}l}{\textit{Shorter horizons ($N=1{,}000$ / $N=500$): Serving Cost at matched $D$ ($\Delta$ in pp, negative favours Exact+Proxy)}} \\
R1   & $N{=}1{,}000,\ D{=}3\%$ & $\mathbf{0.770}_{\pm.014}$ & $0.770$ ($-0.0$) & $0.789$ ($-1.8$) & $0.802$ ($-3.2$) & $0.810$ ($-4.0$) \\
Qwen & $N{=}1{,}000,\ D{=}2\%$ & $\mathbf{0.286}_{\pm.009}$ & --- & $0.317$ ($-3.2$) & $0.344$ ($-5.8$) & $0.417$ ($-13.1$) \\
R1   & $N{=}500,\ D{=}3\%$     & $\mathbf{0.775}_{\pm.024}$ & $0.775$ ($+0.1$) & $0.793$ ($-1.8$) & $0.819$ ($-4.3$) & $0.850$ ($-7.5$) \\
Qwen & $N{=}500,\ D{=}2\%$     & $\mathbf{0.291}_{\pm.005}$ & --- & $0.347$ ($-5.6$) & $0.411$ ($-12.1$) & $0.557$ ($-26.6$) \\
\bottomrule
\end{tabular}
\caption{\textbf{Closed-loop five-target proxy-feedback and extended exact-only cold-start sweeps on MMLU-Pro ($\Delta=512$).} \emph{Top:} full-stream ($5{,}000$ requests) metrics for \emph{Exact+Proxy} and \emph{Endpoint-only} (five-order SD after averaging three rotations per order; Full accuracy $58.23\%$ R1, $81.44\%$ Qwen; $0/750$ total runs violate Theorem~\ref{thm:score}). \emph{Bottom:} paired closed-loop interpolation over adjacent monotone segments without extrapolation comparing \emph{Exact+Proxy} against \emph{Endpoint-only} and extended exact-only cold starts (\emph{Cold-50/100/200}: one exact-only fit after $N_{\mathrm{cold}}$ completions, then frozen, with full cold-start cost billed). Parentheses report $\Delta = \text{Exact+Proxy} - \text{Comparator}$ (pp); ``---'' marks grid points lacking full $5/5$-order monotone overlap.}
\label{tab:app_closed_proxy}
\end{table*}

Under the same matched-exposure protocol at $t=200$, Table~\ref{tab:mechanism_features} isolates each trajectory signal. Augmenting trial confidence with reasoning progress and answer persistence consistently improves prefix AUC, Brier calibration, and matched-disagreement serving cost across $D \le 1\%, 2\%, 4\%$ on both models. Progress delivers the largest single gain by contextualising confidence with remaining budget, while combining all three cues (\emph{Full K1}, Eq.~\eqref{eq:features}) achieves the best or tied-best matched-disagreement cost across all three Qwen thresholds and at $D \le 4\%$ on R1 without test-set feature reselection.

\subsection{Operational Sensitivities: Step Size \texorpdfstring{$\eta$}{eta} and Checkpoint Grid \texorpdfstring{$\Delta$}{Delta}}
\label{app:mech_sens}

\begin{figure*}[t]
\centering
\includegraphics[width=0.96\textwidth]{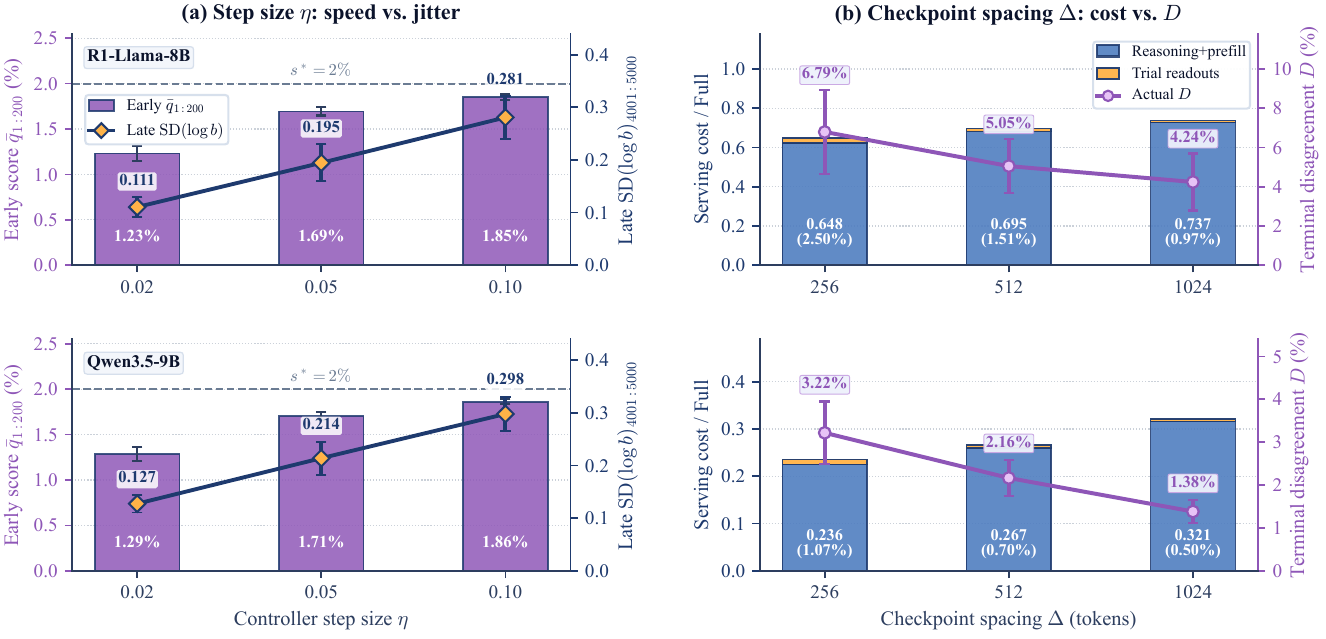}
\caption{\textbf{Operational dynamics across step size $\eta$ and checkpoint spacing $\Delta$ (MMLU-Pro, five orders).} (a)~Early ramp-up $\bar q_{1:200}$ versus late within-stream jitter $\mathrm{SD}(\log b)_{4001:5000}$ ($\Delta=512, s^*=0.02$). (b)~Cold-start cost split into reasoning+prefill and readouts (parentheses: readout \% of Full) alongside realised $D$.}
\label{fig:app_eta_grid}
\end{figure*}

Holding the frozen predictor fixed at $\Delta=512$ and $s^*=0.02$ (Table~\ref{tab:app_eta}, Figure~\ref{fig:app_eta_grid}a), varying $\eta$ fivefold over $\{0.02, 0.05, 0.10\}$ leaves whole-stream serving cost ($0.694$--$0.696$ on R1; $0.257$--$0.259$ on Qwen), disagreement, and accuracy virtually unchanged. Separating early ramp-up from steady-state fluctuation exposes the expected speed--jitter tradeoff consistent with Theorem~\ref{thm:tracking}: larger $\eta$ accelerates early score ramp-up over requests $1$--$200$ while modestly increasing late within-stream $\mathrm{SD}(\log b)_{4001:5000}$. Neither $\eta=0.02$ nor default $\eta=0.05$ ever hits the upper cap $b_{\max}=0.5$.

End-to-end MMLU-Pro replays across $\Delta \in \{256, 512, 1024\}$ (Figure~\ref{fig:app_eta_grid}b, Table~\ref{tab:app_grid}) confirm two practical properties: executed trial readouts remain a small fraction of Full work ($0.97\%$--$2.50\%$ on cold-start R1 and $0.50\%$--$1.07\%$ on cold-start Qwen; checker overhead $<0.09\%$), and varying $\Delta$ moves smoothly along the compute--preservation frontier as predictors retrain at each grid granularity. Comparing Cold and Warm rows further shows that cold-start \method{} nearly matches warm test cost over $5{,}000$ requests without incurring development-stream overhead.

\begin{table*}[t]
\centering
\begin{minipage}[t]{0.49\textwidth}
\centering\fontsize{8pt}{9.6pt}\selectfont
\renewcommand{\arraystretch}{1.0}
\setlength{\tabcolsep}{2.6pt}
\begin{tabular}{@{}lrrrrr@{}}
\toprule
Features ($t=200$) & AUC$\uparrow$ & Brier$\downarrow$ & C@1\%$\downarrow$ & C@2\%$\downarrow$ & C@4\%$\downarrow$ \\
\midrule
\multicolumn{6}{@{}l}{\textit{\textbf{DeepSeek-R1-Distill-Llama-8B}}} \\
Conf.-only   & 0.7941 & 0.1795 & 0.870 & 0.813 & 0.740 \\
Conf.+Pers.  & 0.8048 & 0.1778 & 0.864 & 0.808 & 0.728 \\
Conf.+Prog.  & \textbf{0.8155} & \textbf{0.1713} & \textbf{0.859} & \textbf{0.801} & 0.730 \\
\cmidrule(lr){1-6}
\textbf{Full K1} & 0.8120 & 0.1744 & 0.863 & 0.804 & \textbf{0.727} \\
\midrule
\multicolumn{6}{@{}l}{\textit{\textbf{Qwen3.5-9B}}} \\
Conf.-only   & 0.9446 & 0.0627 & 0.325 & 0.276 & 0.228 \\
Conf.+Pers.  & 0.9468 & 0.0613 & \textbf{0.318} & 0.267 & \textbf{0.224} \\
Conf.+Prog.  & \textbf{0.9486} & \textbf{0.0602} & 0.319 & 0.267 & 0.225 \\
\cmidrule(lr){1-6}
\textbf{Full K1} & 0.9478 & 0.0605 & \textbf{0.318} & \textbf{0.266} & \textbf{0.224} \\
\bottomrule
\end{tabular}
\caption{\textbf{Trajectory-feature ablation at $t=200$ ($\Delta=512$).} Matched-exposure shadows on identical visible prefixes; C@1\%/2\%/4\% denote retrospective Cost@$D{\le}1\%, 2\%, 4\%$ / Full. Best in \textbf{bold}.}
\label{tab:mechanism_features}
\end{minipage}\hfill
\begin{minipage}[t]{0.47\textwidth}
\centering\fontsize{8pt}{9.6pt}\selectfont
\renewcommand{\arraystretch}{1.05}
\setlength{\tabcolsep}{3.4pt}
\begin{tabular}{@{}rrrrrr@{}}
\toprule
$\eta$ & $\bar q_{1:200}$ & SD$_{\mathrm{late}}$ & Cost & $D$ (\%) & Acc. \\
\midrule
\multicolumn{6}{@{}l}{\textit{\textbf{DeepSeek-R1-Distill-Llama-8B}}} \\
0.02 & 1.232 & 0.111 & 0.694 & 5.59 & 56.64 \\
0.05 & 1.693 & 0.195 & 0.694 & 5.57 & 56.65 \\
0.10 & 1.851 & 0.281 & 0.696 & 5.53 & 56.63 \\
\midrule
\multicolumn{6}{@{}l}{\textit{\textbf{Qwen3.5-9B}}} \\
0.02 & 1.287 & 0.127 & 0.258 & 2.47 & 80.52 \\
0.05 & 1.706 & 0.214 & 0.257 & 2.48 & 80.53 \\
0.10 & 1.861 & 0.298 & 0.259 & 2.47 & 80.50 \\
\bottomrule
\end{tabular}
\caption{\textbf{Step-size transients and late threshold jitter ($\Delta=512$, frozen predictor at $s^*=0.02$).} $\bar q_{1:200}$ (\%) is the early score mean; SD$_{\mathrm{late}}$ is the within-stream SD of $\log b$ over requests $4{,}001$--$5{,}000$.}
\label{tab:app_eta}
\end{minipage}
\end{table*}

\begin{table*}[t]
\centering\footnotesize
\setlength{\tabcolsep}{4.6pt}
\begin{tabular}{@{}llrrrrrrr@{}}
\toprule
Model & Protocol & $\Delta$ & Test cost & Dev-incl.\ cost & Readout (\%) & $\bar q$ (\%) & $D$ (\%) & Acc.\ (\%) \\
\midrule
R1 & Cold & 256  & 0.648 & --    & 2.50 & 1.986 & 6.79 & 56.44 \\
R1 & Cold & 512  & 0.695 & --    & 1.51 & 1.985 & 5.05 & 56.78 \\
R1 & Cold & 1024 & 0.737 & --    & 0.97 & 1.982 & 4.24 & 57.13 \\
R1 & Warm & 256  & 0.696 & 0.751 & 2.67 & 2.001 & 5.87 & 56.52 \\
R1 & Warm & 512  & 0.694 & 0.749 & 1.51 & 2.001 & 5.60 & 56.63 \\
R1 & Warm & 1024 & 0.749 & 0.808 & 0.98 & 2.000 & 3.96 & 57.14 \\
\midrule
Qwen & Cold & 256  & 0.236 & --    & 1.07 & 1.985 & 3.22 & 80.19 \\
Qwen & Cold & 512  & 0.267 & --    & 0.70 & 1.985 & 2.16 & 80.65 \\
Qwen & Cold & 1024 & 0.321 & --    & 0.50 & 1.984 & 1.38 & 80.90 \\
Qwen & Warm & 256  & 0.231 & 0.251 & 1.05 & 1.999 & 3.35 & 80.12 \\
Qwen & Warm & 512  & 0.257 & 0.280 & 0.68 & 1.999 & 2.49 & 80.53 \\
Qwen & Warm & 1024 & 0.313 & 0.341 & 0.49 & 2.000 & 1.50 & 80.89 \\
\bottomrule
\end{tabular}
\caption{\textbf{Five-order MMLU-Pro end-to-end checkpoint-grid sensitivity ($s^*=0.02$).} Dev-incl.\ cost charges the $400$-request dev stream once against the $5{,}000$-request test Full denominator; Readout (\%) is executed trial-readout work as a share of Full. Predictors retrain at each grid.}
\label{tab:app_grid}
\end{table*}

\end{document}